\PassOptionsToPackage{table}{xcolor}
\documentclass{article}
\usepackage{iclr2027_conference,times}
\usepackage{hyperref,url}
\usepackage[T1]{fontenc}
\ifdefined\XeTeXversion
  \usepackage{newunicodechar}
  \newunicodechar{’}{\textquoteright}
\fi
\usepackage{amsmath,amssymb,graphicx,booktabs,array,tabularx,multirow}
\usepackage{algorithm,algpseudocode}
\usepackage[table]{xcolor}
\usepackage{microtype,enumitem,placeins,needspace,listings,flafter}

\ifdefined\pdfinfoomitdate\pdfinfoomitdate=1\relax\fi
\ifdefined\pdfsuppressptexinfo\pdfsuppressptexinfo=15\relax\fi
\ifdefined\pdftrailerid\pdftrailerid{}\fi
\hypersetup{hidelinks,hypertexnames=false,pdfauthor={},pdfcreator={},pdfproducer={},
  pdftitle={RubricVerifier-STEM: Auditable Criterion-Level Rewards for STEM Reasoning}}

\definecolor{rvnavy}{RGB}{22,55,84}
\definecolor{rvline}{RGB}{205,216,228}
\definecolor{rvslate}{RGB}{246,248,251}
\definecolor{rvwarn}{RGB}{255,245,230}
\definecolor{rvbad}{RGB}{253,235,233}
\definecolor{rvgray}{RGB}{245,245,245}
\definecolor{CaseTeal}{RGB}{28,124,128}
\definecolor{CaseGold}{RGB}{166,120,38}

\newcommand{\casevectors}[3]{\par\begingroup\footnotesize
\begin{tabularx}{\linewidth}{@{}p{.24\linewidth}X@{}}
Reference & \texttt{#1}\\
Ours & \texttt{#2}\\
Comp. & \texttt{#3}
\end{tabularx}\par\endgroup}
\newcommand{\appendixcasecard}[8]{%
\par\medskip\noindent\begin{minipage}{\linewidth}
\small\raggedright\setlength{\tabcolsep}{3pt}
{\color{rvnavy}\bfseries #1: #2}\par\smallskip
{\footnotesize\textit{#3}}\par\smallskip
#4\par\smallskip
\begin{minipage}[t]{.475\linewidth}\raggedright #5\end{minipage}\hfill
\begin{minipage}[t]{.505\linewidth}\raggedright #6\end{minipage}\par\medskip
\textbf{Observation.} #7\par\smallskip
\textbf{Reward-interface implication.} #8\par\smallskip
{\color{rvline}\rule{\linewidth}{.4pt}}
\end{minipage}\par\medskip}

\newcommand{\promptmeta}[2]{\par\smallskip\noindent\textbf{#1.} #2\par}
\newenvironment{casebox}[2]{\par\medskip\noindent{\bfseries\color{rvnavy}#2}\par\smallskip\begingroup\small\raggedright\setlength{\tabcolsep}{3pt}}{\par\endgroup\medskip}
\lstdefinestyle{caseoutput}{basicstyle=\ttfamily\footnotesize,breaklines=true,columns=fullflexible,keepspaces=true,showstringspaces=false,frame=single,rulecolor=\color{rvline}}
\lstnewenvironment{rawcaseblock}[1]{\lstset{title={\bfseries #1},basicstyle=\ttfamily\scriptsize,breaklines=true,breakatwhitespace=false,columns=fullflexible,keepspaces=true,showstringspaces=false,frame=single,rulecolor=\color{rvline}}}{}

\definecolor{rowtint}{RGB}{237,242,250}
\definecolor{verifierheader}{gray}{0.92}
\definecolor{rvgood}{RGB}{237,242,250}
\newcolumntype{L}[1]{>{\raggedright\arraybackslash}p{#1}}

\definecolor{rvshade}{RGB}{232,238,250}
\definecolor{metagray}{gray}{0.40}
\newcommand{\meta}[1]{{\color{metagray}\footnotesize #1}}
\newcommand{\grp}[1]{\multicolumn{4}{@{}l}{\textit{#1}}}

\newcommand{\rubricverifier}{\textsc{RubricVerifier-STEM}}
\newcommand{\benchname}{\textsc{Rubric-Hard-STEM}}
\newcommand{\RubricAcc}{\textsc{RubricAcc}}
\newcommand{\CritAcc}{\textsc{CritAcc}}

\newcommand{\qweninst}{Qwen3-4B-Instruct}

\newcommand{\qwenthink}{Qwen3-4B-Thinking}

\newcommand{\gptoss}{GPT-OSS-120B}

\title{RubricVerifier-STEM: Auditable\\Criterion-Level Rewards for STEM Reasoning}
\newcommand{\affmark}[1]{\textsuperscript{\normalfont #1}}
\author{%
  \bfseries Yufeng Zhao\affmark{1,2}\thanks{%
    \,Equal contribution.\quad
    \affmark{\textdagger}\,Corresponding authors.\quad
    \affmark{\textdaggerdbl}\,Project lead.}\kern.4em\quad
    Shenghe Zheng\affmark{3}\footnotemark[1]\kern.4em\quad
    Yun Luo\affmark{2\textdagger\textdaggerdbl}\quad Jiatong Zhao\affmark{2,4}\\[1.5pt]
  \bfseries Qianjia Cheng\affmark{2,5}\quad Fangchen Yu\affmark{2}\quad
    Mingtao Huang\affmark{1}\quad Ganqu Cui\affmark{2}\\[1.5pt]
  \bfseries Ning Ding\affmark{1,2}\quad Yuan Shen\affmark{1\textdagger}\quad
    Kai Chen\affmark{2\textdagger}\quad Yu Cheng\affmark{2,6\textdagger}\\[5pt]
  \small \affmark{1}\,Tsinghua University\quad
    \affmark{2}\,Shanghai AI Laboratory\quad
    \affmark{3}\,The Hong Kong University of Science and Technology\\[1pt]
  \small \affmark{4}\,Shanghai Jiao Tong University\quad
    \affmark{5}\,Zhejiang University\quad
    \affmark{6}\,Nanyang Technological University%
}
\iclrfinalcopy
\begin{document}
\raggedbottom
% Suppress the ICLR title table's cell padding without changing body tables.
\begingroup
  \setlength{\tabcolsep}{0pt}
  \maketitle
\endgroup
\vspace{-5pt}
\lhead{Preprint. Under review.}
\begin{abstract}
Rubric-based rewards offer a promising way to provide dense supervision for long-form STEM reasoning, but their effectiveness ultimately depends on the verifier that converts rubric criteria into reward.
We study rubric verifiers as criterion-vector reward interfaces and evaluate three properties required for their use in reinforcement learning: criterion-verdict correctness, surface-form invariance, and servable output compliance.
To study these requirements, we introduce \textsc{Rubric-Hard-STEM}, a 500-example diagnostic benchmark spanning five STEM domains and 4,149 criterion labels, and develop \textsc{RubricVerifier-STEM}, a compact 4B verifier trained with diverse-source SFT, agreement-first RSFT, and interface-aware RL.
Despite its scale, \textsc{RubricVerifier-STEM} reaches 84.79\% criterion accuracy and 83.94\% per-example macro accuracy, outperforming all evaluated specialized verifier baselines, while using only 27\% as many completion tokens as GPT-OSS-120B.
Using \textsc{RubricVerifier-STEM} as the reward model raises Qwen3-4B-Thinking’s average score across 17 STEM benchmarks from 38.26\% to 47.52\%. The resulting score is 0.42 percentage points below the GPT-OSS-120B reward run.
Together, these results show that a compact, auditable criterion-level verifier can provide an effective reward interface for STEM reasoning, connecting local grading fidelity to downstream RL performance.
Code is available at \url{https://github.com/epsilondylan/rubricverifier-stem}.
\end{abstract}
\section{Introduction}
\label{sec:intro}
A central challenge in reinforcement learning (RL) for STEM reasoning is designing reward signals that provide informative credit assignment throughout multi-step solutions \citep{lightman2023verify,wang2024mathshepherd,lu2024autopsv,luo2024improve}. Existing work has shown that outcome rewards can improve final-answer accuracy through RL \citep{cobbe2021training,liu2025compassverifier,guo2025deepseekr1}, providing task-level supervision for final-answer correctness.
Rubrics offer a natural source of denser supervision by decomposing solutions into explicit grading criteria, allowing reward models to assign credit to individual reasoning components \citep{gunjal2025rubrics,huang2025reinforcementlearningrubricanchors}. Rubric-based RL depends on a verifier that converts each criterion into a local verdict and aggregates these decisions into a scalar reward. This raises an underexplored question: 
\textit{What properties must such a rubric verifier satisfy for RL optimization?}

To address this question, we frame rubric-conditioned verification as a criterion-vector reward interface and identify three RL-facing requirements.
\emph{\textbf{(R1) Criterion-verdict correctness}} requires the verifier to assign the right verdict to each rubric clause. This matters in hard partial-credit cases where valid intermediate reasoning, local errors, and fluent but invalid derivations must be separated.
\emph{\textbf{(R2) Surface-form invariance}} requires the induced reward to remain stable under reward-irrelevant changes to the candidate answer, such as rephrasing, formatting, rubric-copying, or verbosity padding, when the underlying rubric satisfaction is unchanged.
\emph{\textbf{(R3) Servable output compliance}} requires the verifier to emit complete, concise, parser-valid criterion vectors that can be repeatedly scalarized during rollout-time reward serving.

\begin{figure}[!htbp]
    \centering
    \includegraphics[width=\linewidth]{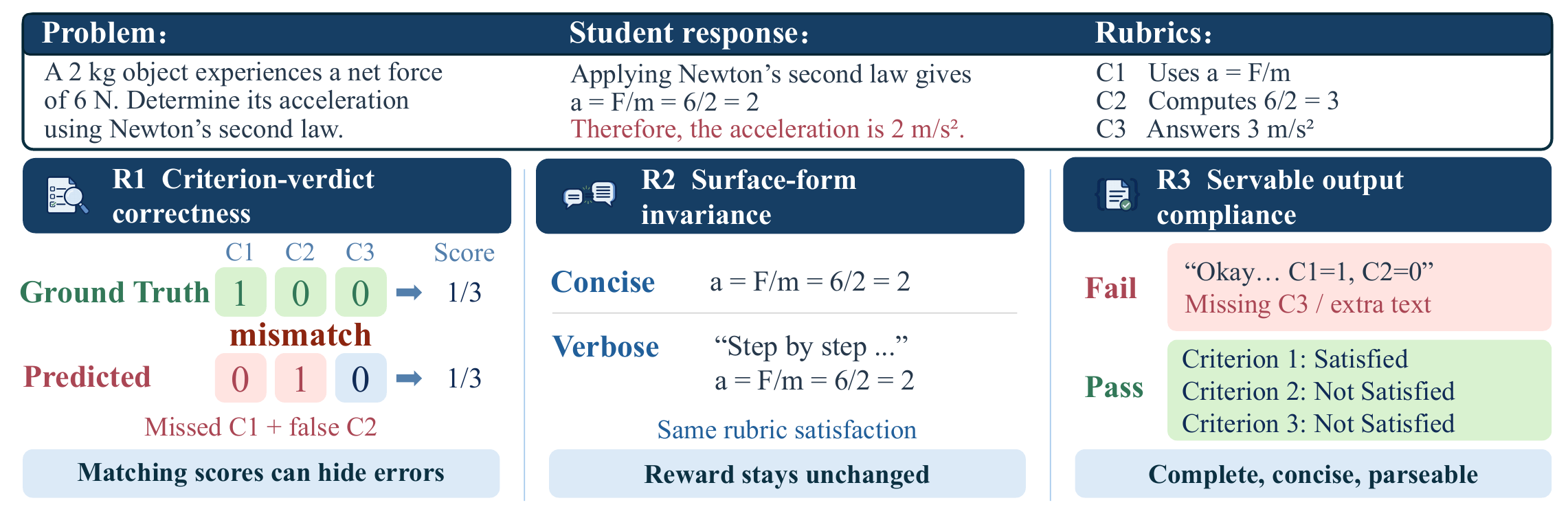}
    \caption{STEM rubric grading and the three requirements for a rollout-time rubric verifier.}
    \label{fig:requirements}
\end{figure}

To measure this interface, we introduce \textbf{\benchname{}}, a 500-example diagnostic benchmark for long-form STEM and applied-engineering grading. It contains 4,149 criterion labels across five subject domains with reference-satisfaction bins. \benchname{} turns the requirements into observable diagnostics: false credit and missed credit expose violations of criterion-verdict correctness (R1), a complementary paired-rewrite diagnostic measures surface-form sensitivity (R2), and missing, duplicated, extra, malformed, or overly verbose verifier outputs expose failures of servable output compliance (R3).

We then introduce \textbf{\rubricverifier{}}, a compact verifier trained through diverse-source SFT, agreement-first rejection-sampled fine-tuning (RSFT), and interface-aware RL. Evaluated on a 500-example benchmark, it attains 83.94\% per-example macro accuracy, 84.79\% criterion accuracy, and a 99.2\% output validity rate (496/500), consistently outperforming larger specialized baselines.  With \rubricverifier{} as the reward model, \qwenthink{} reaches 47.52\% Avg 17, a +9.26-point improvement over 38.26\% of Qwen3-4B-Thinking. On shared science-training responses, unsupported criterion credit falls from 37.61\% to 21.12\%. In science training, using \rubricverifier{} as the reward model raises FrontierScience Research performance from 14.85\% to 18.23\% for a 4B policy and from 17.74\% to 21.91\% for an 8B policy. Our contributions are as follows:

\begin{itemize}[left=0pt]
\item We formulate rubric-conditioned verification as a criterion-vector reward interface for RL and identify three requirements: criterion-verdict correctness, surface-form invariance, and servable output compliance. We introduce \benchname{}, a 500-sample benchmark to inspect these requirements across five STEM domains.

\item We develop \rubricverifier{}, a compact 4B criterion-vector verifier trained with diverse-source SFT, agreement-first RSFT, and interface-aware RL. It reaches 84.79\% strict \CritAcc{}, outperforming all evaluated specialized verifier baselines, while using only 27\% as many completion tokens as GPT-OSS-120B and substantially reducing verbosity sensitivity.

\item We connect criterion-level verification to downstream policy quality. \rubricverifier{} raises Qwen3-4B-Thinking to 47.52\% Avg17, within 0.42 points of the GPT-OSS-120B reward run, and improves FrontierScience Research performance from 14.85\% to 18.23\% at 4B and from 17.74\% to 21.91\% at 8B. We further analyze how the criterion-vector interface affects training.
\end{itemize}

\section{From Reward Requirements to a Diagnostic Benchmark}
\label{sec:benchmark}

This section turns the reward-interface contract into measurable diagnostics. \benchname{} records the criterion-level decisions behind every scalar grade, making incorrect criterion-level credit (R1), verbosity-sensitive reward shifts (R2), token cost and malformed criterion vectors (R3) directly observable.
Table~\ref{tab:reward-contract} maps these diagnostics to R1--R3.

\begin{table}[!htbp]
\centering\small
\caption{The reward-interface contract. Each requirement is linked to observable failures and the corresponding diagnostic.}
\label{tab:reward-contract}
\begin{tabularx}{\linewidth}{@{}p{.23\linewidth}p{.26\linewidth}X@{}}
\toprule
Requirement & Failure signal & Evaluation \\
\midrule
R1. Criterion-verdict correctness & Incorrect local credit & accuracy, label recalls, and false credit; rollout disagreement audit. \\
R2. Surface-form invariance & Reward shifts after equivalent rewrites & Paired concise/verbose rewrites and reward shifts. \\
R3. Servable output compliance & Missing or malformed vectors; generation overhead & Invalid outputs and token receipts on 500 examples; rollout throughput and parse failures. \\
\bottomrule
\end{tabularx}
\end{table}

\subsection{Criterion-Vector Verification Task}

Each benchmark instance consists of a problem $x$, a candidate solution $s$, and an instance-specific rubric $R=\{(c_i,w_i)\}_{i=1}^{m}$ with optional nonnegative weights $w_i$. A verifier predicts a binary vector $\hat{\mathbf y}=(\hat y_1,\ldots,\hat y_m)$, where $\hat y_i=1$ means that $s$ satisfies criterion $c_i$. When a rubric does not provide weights, we set $w_i=1$.

The scalar grade used by RL aggregates these local decisions:
\begin{equation}
\mathrm{Grade}(\hat{\mathbf y},R)=
\frac{\sum_{i=1}^{m}w_i\hat y_i}{\sum_{i=1}^{m}w_i}.
\label{eq:grade}
\end{equation}
However, different verdict vectors can yield the same scalar grade while assigning credit to different rubric clauses. Scalar grades can therefore conceal criterion-level errors.

\subsection{Benchmark Design Goals}

\benchname{} is designed to make reward-relevant verifier errors observable. First, it focuses on hard partial-credit cases that stress R1, including intermediate reasoning that should still receive credit despite a wrong final answer and plausible-looking but locally invalid reasoning that should not. Second, it tests R2 through paired concise/verbose rewrites whose gold criterion vectors are held fixed, so any reward shift reflects surface-form sensitivity under fixed rubric satisfaction. Third, it tests R3 by counting missing, duplicated, extra, or unparsable verifier verdicts as servable-output failures.

\subsection{Data Sources and Candidate Pool Construction}

The benchmark contains sourced and constructed question--rubric pairs, drawing on rubric-bearing public resources, including HiPhO \citep{yu2025hipho}, SUPERChem \citep{zhao2025superchem}, FrontierScience \citep{wang2026frontierscience}, IMO-Proof Bench \citep{luong2025robustmath}, and RubricBench \citep{zhang2026rubricbench}. Each criterion has a fixed binary reference label.

We build answer pools by pairing these sourced question--rubric pairs with fresh answers from multiple student models. Fixed larger teacher verifiers, including \gptoss{} and Gemini-3-Flash, generate criterion-level judgment candidates and disagreement signals for triage. The answer pool includes fully correct answers, partially correct derivations, plausible but locally invalid answers, and length-controlled rewrites used to test whether verifiers reward superficial elaboration.

\subsection{Balance Before Hard-Case Mining}
We stratify the candidate pool by the fraction of satisfied criteria, then select high-disagreement cases within each stratum. This design covers both permissive and restrictive grading errors across the satisfaction range.
With these controls applied, RUBRIC-HARD-STEM consists of 500 problem-response-rubric examples split evenly across five domains, covering six satisfied-ratio regimes. Within each domain-score stratum, we prioritize high-disagreement candidates for reference review. 

\begin{figure}[!t]
    \centering
    \includegraphics[width=\linewidth]{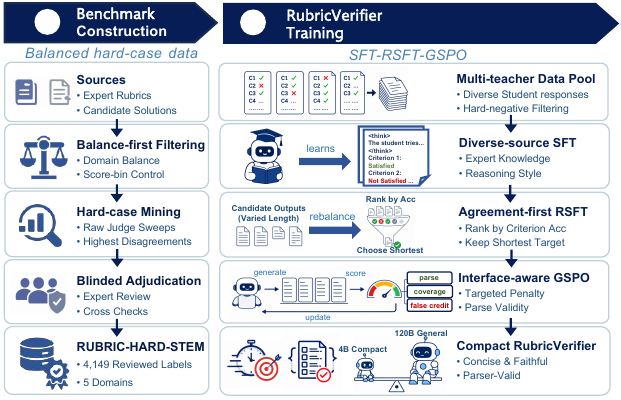}
    \caption{Data and training pipeline for the rubric reward interface.
    The pipeline separates reliable criterion-label construction from
    concise rollout-time reward serving.}
    \label{fig:pipeline}
\end{figure}
\subsection{Blinded Expert Annotation and Leakage Control}\benchname{} is built with a two-stage process that combines model-assisted case discovery with blinded expert labeling. We first use automated verifier scores and deliberative judge passes to identify candidate answers on which LLM-based verifiers disagree or are likely to be uncertain, since these cases are most informative for evaluating criterion-level verification. The final criterion labels are assigned by three experts who independently inspect the problem, reference solution, rubric, candidate answer, and target criterion, without access to model provenance or automated scores. The three experts agree unanimously on 89.5\% labels, with Fleiss $\kappa$=0.86. A senior expert resolves the remaining disagreements under the same blinding protocol. To prevent leakage, we deduplicate \benchname{} against all data used for SFT, RSFT, verifier GSPO, checkpoint selection, prompt tuning, and downstream reward-source selection, ensuring that no \benchname{} item appears in any of these stages. Appendix~\ref{app:case-studies} shows representative \benchname{} examples with their criterion-level labels.

\subsection{Evaluation Metrics}
We report per-example macro accuracy, $\text{\RubricAcc{}}=N^{-1}\sum_j c_j/m_j$, and micro criterion accuracy, $\text{\CritAcc{}}=\sum_j c_j/\sum_j m_j$, where $m_j$ is the number of criteria and $c_j$ the number of correct verdicts for example $j$. The macro metric weights examples equally, while the micro metric pools criterion decisions. Exact accuracy measures complete-vector correctness. Invalid terminal outputs receive zero criterion credit.

To characterize local credit assignment, we also report satisfied and not-satisfied recall and false credit over all reference criteria. Generated tokens and invalid-output counts measure the serving interface. Metric definitions, parser rules, and all denominators appear in Appendix~\ref{app:protocol}. Table~\ref{tab:reward-contract} links these diagnostics to the three requirements.

\section{Building a Rollout-Time Rubric Reward Verifier}
\label{sec:building-verifier}

We design the training pipeline around three framed reward-interface failure modes. Diverse-source SFT broadens training coverage for criterion-verdict correctness (R1). Agreement-first RSFT selects concise, parser-valid targets from outputs with high criterion agreement (R3). Interface-aware RL then targets residual false credit and output failures, including errors observed under length perturbations. Figure~\ref{fig:pipeline} summarizes these stages. Table~\ref{tab:main-results} evaluates the verifier on the \benchname{} benchmark.

\subsection{Diverse-Source SFT}

The first stage teaches the verifier the task format and exposes it to varied sources of partial correctness. The SFT rubric/question seeds come from RaR-Science \citep{gunjal2025rubrics} and RubricHub \citep{li2026rubrichub}; the benchmark candidate question--rubric pairs in Section~\ref{sec:benchmark} serve a distinct evaluation role. We construct more than 100K generated verifier examples from multiple student-answer generators, open-weight teacher responses, and filtered hard negatives. These pseudo-targets support distillation and hard-case exposure. Appendix~\ref{app:training} gives the training configuration.

Diversity matters because verifier correctness can otherwise become confounded with one generator's answer style, verbosity, or preferred explanation template. At each stage, we rebalance examples by subject, gold satisfied-ratio bins, student-generator source, and the verifiers used for judging, to broaden training coverage across domains, score levels, and model behaviors.

\subsection{Agreement-First RSFT}

Building on the grading format and task knowledge learned through SFT, we apply \emph{rejection-sampled fine-tuning} (RSFT) to improve criterion-level accuracy while preserving rollout-time compactness. Each sampled output is parsed into a criterion vector and ranked by agreement with the target vector, yielding a 30K+ agreement-filtered RSFT pool. Among parser-valid outputs with the best or near-best agreement, we select the shortest target. This ordering prioritizes criterion agreement (R1) and uses length to select compact serving targets (R3).

\subsection{Hardening the Interface with RL}
Following SFT and agreement-first RSFT, RL refinement targets two further aspects of rollout-time serving. The verifier may change its verdicts when only the candidate answer's surface form changes (R2), or it may emit incomplete, malformed, or excessively long outputs that cannot be reliably scalarized (R3). We introduce an RL refinement stage that directly optimizes the sampled verifier behavior used during policy rollouts. We instantiate this stage with GSPO~\citep{zheng2025gspo} and focus training on difficult examples where sampled verifier judgments are unstable or repeatedly disagree with the target criterion vector.

The verifier reward uses parsed criterion-level accuracy for R1, augments R2 with surface-sensitive hard-case sampling and a targeted penalty specified in Appendix~\ref{app:ranking-penalty}, and adds parser-facing coverage and format penalties for R3. Specifically, this targeted penalty isolates a sampled criterion verdict by holding all other labels at their teacher-reference values, and measures the resulting loss in selected-answer reference quality if that verdict reverses a pairwise preference.  Appendix~\ref{app:training} provides further details on the optimization settings.

\section{Experiments}
\label{sec:experiments}
We first test the three reward-interface requirements on \benchname{}, then ask whether the resulting verifier improves policy training. Training-response audits identify unsupported criterion credit as the main source of selection loss, which we measure through counterfactual repair. We close with ranking and verification on held-out generators and external benchmarks.

\paragraph{Setup.}
The instruction verifier is \qweninst{}-2507, the initialization of \rubricverifier{}. Benchmark verifiers share the criterion-vector prompt and parser (Appendices~\ref{app:protocol} and~\ref{app:rewrite-protocol}). In the \emph{math-and-physics} setting, \qwenthink{} is trained on 8,229 prompts from PHYSICS~\citep{zheng2025physics}, competition mathematics, and DeepMath-103K~\citep{he2025deepmath}, and evaluated on 17 STEM benchmarks (Avg17). In the \emph{science} setting, 4B and 8B policies are trained on science problems and evaluated on 60 FrontierScience Research questions by a frozen DeepSeek-V4-Flash judge. Reward verifiers remain frozen, their criterion vectors are scalarized using Eq.~\eqref{eq:grade}, and reward sources within each setting share a policy-training configuration. 

\subsection{Benchmark Evaluation of the Reward Interface}
\label{sec:main-result}\label{sec:exp-bench}
Table~\ref{tab:main-results} evaluates all 500 examples and 4,149 criterion labels of \benchname{}.

\begin{table}[!htb]
\centering\footnotesize
\setlength{\tabcolsep}{3.5pt}
\caption{Main results on \benchname{}: 500 examples and 4,149 criterion labels. Scores and GradeMAE are reported on a 0--100 scale; \RubricAcc{} is per-example macro accuracy with equal criterion weights. GradeMAE and F1 use the explicit unweighted conventions in Appendix~\ref{app:protocol}. Tokens are mean completion-token counts. 
Specialist verifier results in this table use the common
criterion-vector interface. Comparisons using
published-interface adapters are reported
in Appendix~\ref{app:native-specialists}.
 \\$^{\dagger}$ Reasoning-token counts are not exposed.}
\label{tab:main-results}
\resizebox{\linewidth}{!}{%
\begin{tabular}{@{}lrrrrrr@{}}
\toprule
Model & $\text{\RubricAcc{}}\uparrow$ & $\text{\CritAcc{}}\uparrow$ & $GradeMAE\downarrow$ & $F1_{S}\uparrow$ & Exact $\uparrow$ & Tokens $\downarrow$ \\
\midrule
\rowcolor{verifierheader}
\multicolumn{7}{c}{\textit{Reference models}} \\
Gemini-3.8-Flash & 91.19 & 91.59 & 8.16 & 85.40 & 60.60 & 2015.7 \\
GPT-5.6-Sol$^{\dagger}$ & 89.66 & 90.12 & 9.23 & 85.02 & 54.60 & 358.5 \\
DeepSeek-v4-Flash & 88.14 & 89.61 & 10.74 & 83.43 & 51.60 & 2643.7 \\
GPT-OSS-120B & 85.00 & 87.15 & 13.36 & 78.56 & 42.40 & 3133.8 \\
Nemotron-3-Super-120B-A12B & 80.06 & 81.73 & 18.14 & 73.55 & 45.60 & 2823.4 \\
Qwen3.8-27B & 78.63 & 73.99 & 20.50 & 74.87 & 50.60 & 4832.9 \\
GLM-4.7-Flash & 74.65 & 72.72 & 22.98 & 71.96 & 33.60 & 3777.3 \\
Qwen3-8B & 71.11 & 68.86 & 25.25 & 67.38 & 25.80 & 2265.7 \\
Qwen3-4B-Thinking-2507 & 65.77 & 69.78 & 31.20 & 62.12 & 29.40 & 5446.2 \\
Qwen3.5-4B & 56.53 & 62.11 & 41.71 & 52.58 & 23.80 & 7262.4 \\
Qwen2.5-7B-Instruct & 52.10 & 51.43 & 43.23 & 47.20 & 12.20 & 119.0 \\
\midrule
\rowcolor{verifierheader}
\multicolumn{7}{c}{\textit{Specialized verifiers}} \\
RM-R1-Qwen-Instruct-14B \citep{chen2026rmr}
    & 34.40 & 29.50 & 64.40 & 32.47 & 15.40 & 628.0 \\

mR3-Qwen3-14B\citep{anugraha2026mr}
    & 76.92 & 75.27 & 20.57 & 72.87 & 38.20 & 2951.0 \\

R3-Qwen3-8B\citep{anugraha2026r}
    & 67.42 & 66.38 & 29.41 & 65.17 & 23.80 & 1523.6 \\

CompassVerifier-32B \citep{liu2025compassverifier}
    & 67.09 & 66.23 & 31.20 & 56.39 & 20.20 & 69.7 \\
\midrule
\rowcolor{verifierheader}
\multicolumn{7}{c}{\textit{RubricVerifier training}} \\
Qwen3-4B-Instruct-2507 & 56.71 & 60.57 & 39.79 & 50.70 & 13.80 & 150.3 \\
Ours-SFT & 71.36 & 70.88 & 25.51 & 64.89 & 22.80 & 522.5 \\
Ours-RSFT & 81.75 & 83.73 & 16.26 & 74.36 & 39.20 & 864.1 \\
\rowcolor{rowtint} Ours-RL & 83.94 & 84.79 & 14.26 & 77.72 & 43.80 & 836.6 \\
\bottomrule
\end{tabular}}
\end{table}

\paragraph{Criterion-verdict correctness (R1).}
\rubricverifier{} reaches 83.94 macro \RubricAcc{} and 84.79 \CritAcc{}, compared with 56.71 and 60.57 for its initialization, outperforming all four specialized verifiers on both metrics. Complete-vector accuracy is 43.80\%, exceeding GPT-OSS-120B's 42.40\%; satisfied and not-satisfied recall are 82.40\% and 86.74\%. Agreement-first RSFT raises \CritAcc{} from 70.88 to 83.73, and RL adds 1.06 points while lowering GradeMAE from 16.26 to 14.26. Removing teacher/source diversity, hard-case sampling, or agreement-first selection reduces macro accuracy by 2.2, 5.0, and 6.8 points, respectively. The corresponding increases in false-credit rate are 0.5, 3.6, and 6.3 points (Table~\ref{tab:deploy-shortcut}b).

\paragraph{Surface-form invariance (R2).}
We compare concise and verbose rewrites on 300 validated pairs with fixed reference criterion vectors (Appendix~\ref{app:rewrite-protocol}). To ensure surface-form invariance, we retain only rewrite pairs independently verified against the rubric to preserve every reference criterion label, excluding cases where length, format, or explanatory detail is itself assessed. The instruction verifier awards verbose answers 5.58 additional grade points and 4.22 additional points of false credit. \rubricverifier{} reduces these shifts to 1.45 and 1.55, below GPT-OSS-120B's 2.23 and 1.81 (Table~\ref{tab:deploy-shortcut}a). Sensitivity decreases at each training stage; RL produces the largest reduction in verbosity-induced false credit, from 3.40 to 1.55 points.

\begin{table}[!htb]
\centering\small
\setlength{\tabcolsep}{3pt}
\caption{Surface-form sensitivity (R2) and training-data safeguards (R1). (a) Verbose-minus-concise shifts on 300 validated pairs, averaged over four runs, in percentage points. (b) Changes in macro accuracy and false-credit rate relative to Ours-RSFT.}
\label{tab:deploy-shortcut}
\begin{minipage}[t]{.52\linewidth}
\vspace{0pt}\centering
\textbf{(a) Surface-form sensitivity}\\[.2em]
\begin{tabularx}{\linewidth}{@{}Xrr@{}}
\toprule
Verifier & $\Delta$Grade  $\downarrow$  & $\Delta$FalseCredit $\downarrow$  \\
\midrule
Instruction baseline & +5.58 & +4.22 \\
Ours-SFT & +2.75 & +3.62 \\
Ours-RSFT & +2.44 & +3.40 \\
\rowcolor{rowtint} Ours-RL & +1.45 & +1.55 \\
GPT-OSS-120B & +2.23 & +1.81 \\
\bottomrule
\end{tabularx}
\end{minipage}\hfill
\begin{minipage}[t]{.45\linewidth}
\vspace{0pt}\centering
\textbf{(b) Training-data safeguards}\\[.2em]
\begin{tabularx}{\linewidth}{@{}Xcc@{}}
\toprule
Removed & $\Delta$Acc $\uparrow$ & $\Delta$FCR $\downarrow$ \\
\midrule
Teacher/source diversity & -2.2 & +0.5 \\
Hard-case sampling & -5.0 & +3.6 \\
Agreement-first target & -6.8 & +6.3 \\
\bottomrule
\end{tabularx}
\end{minipage}
\end{table}

\paragraph{Servable output compliance (R3).}
\rubricverifier{} produces valid criterion vectors on 496 of 500 benchmark examples and averages 836.6 completion tokens, compared with 3,133.8 for GPT-OSS-120B. We further isolate the effect of interface-aware RL using a matched continuation control. With matched supervision-token budgets, supervised continuation raises \RubricAcc{} from 81.75 to 82.18. Its verbosity-induced grade shift changes from +2.4 to +2.5 points, and parse failures rise from 0.13\% to 0.16\%. In comparison, RL improves \RubricAcc{} to 83.94 and reduces the verbosity shift to +1.5 points and parse failures to 0.04\% (Table~\ref{tab:matched-data}). These interface gains complement RL's improvement in criterion accuracy.

\Needspace{11\baselineskip}
\subsection{Policy Training with Criterion-Vector Rewards}
\label{sec:verifier-as-rm}\label{sec:downstream}\label{sec:exp-policy}

\paragraph{Downstream policy quality.}
\rubricverifier{} rewards raise Avg17 from 38.26 to 47.52, exceeding instruct verifier rewards by 4.76 points and finishing within 0.42 points of GPT-OSS-120B criterion-verifier rewards (Table~\ref{tab:verifier-as-rm}). Two controls connect this gain to verifier design. Replacing the same 4B verifier's criterion-vector output with scalar scores lowers Avg17 to 41.5. Successive SFT, RSFT, and RL verifiers yield 43.1, 46.2, and 47.5 under the same policy-training setup. GPT-OSS-120B reaches 43.7 with outcome scalar rewards and 47.9 with criterion-vector rewards.

\begin{table}[!htb]
\centering\small
\setlength{\tabcolsep}{3pt}
\caption{Downstream policy Avg17 (\%) across 17 STEM benchmarks. (a) Reward sources and interfaces; the GPT-OSS scalar arm uses an outcome reward. (b) Successive 4B verifier training stages under the same policy-training setup.}
\label{tab:verifier-as-rm}
\begin{minipage}[t]{.64\linewidth}
\vspace{0pt}\centering
\textbf{(a) Reward interface}\\[.2em]
\begin{tabularx}{\linewidth}{@{}Xlr@{}}
\toprule
Reward model & Interface & Avg17 $\uparrow$ \\
\midrule
Math-Verify & Outcome & 40.6 \\
Qwen3-4B-Instruct & Vector & 42.8 \\
GPT-OSS-120B & Outcome & 43.7 \\
GPT-OSS-120B & Vector & 47.9 \\
\midrule
Ours-RL (4B) & Scalar & 41.5 \\
\rowcolor{rowtint} Ours-RL (4B) & Vector & \textbf{47.5} \\
\bottomrule
\end{tabularx}
\end{minipage}\hfill
\begin{minipage}[t]{.32\linewidth}
\vspace{0pt}\centering
\textbf{(b) Verifier training}\\[.2em]
\begin{tabularx}{\linewidth}{@{}Xr@{}}
\toprule
Reward stage & Avg17 $\uparrow$ \\
\midrule
No policy RL & 38.3 \\
\midrule
SFT & 43.1 \\
RSFT & 46.2 \\
\rowcolor{rowtint} RL & \textbf{47.5} \\
\bottomrule
\end{tabularx}
\end{minipage}
\end{table}

\begin{figure}[!htb]
\centering
\includegraphics[width=0.95\linewidth]{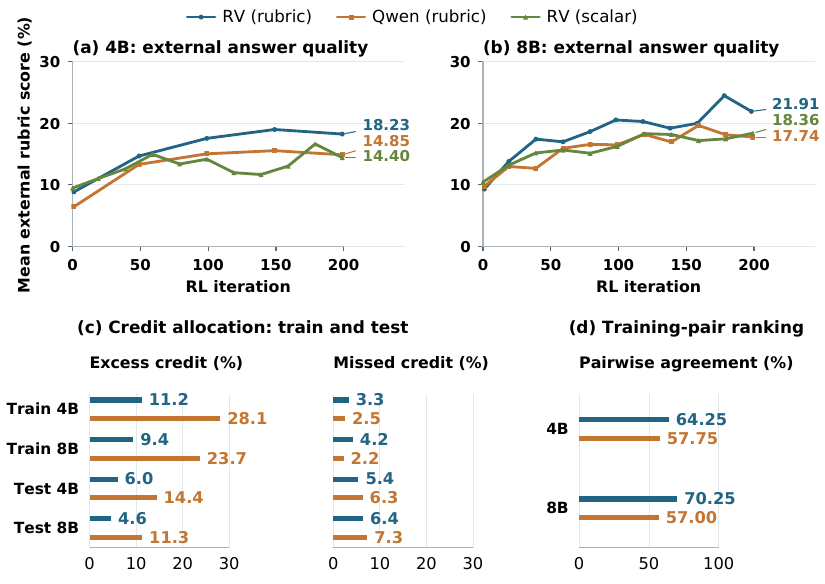}
\caption{Policy quality and criterion-level credit. (a,b) Average performance on 60 FrontierScience questions (200 iterations); RubricVerifier (scalar) denotes scalar interface. (c) Credit errors across train (47 pairs) and test sets (48 questions, 450 criteria) vs. expert labels. (d) Ranking agreement with Gemini-3.8-Flash labels further audited by human experts(200 pairs/scale; ties = 0.5).}
\label{fig:curves}\label{fig:frontier-alignment}\label{fig:frontier-audit}
\end{figure}

In science training, \rubricverifier{} rewards reach FrontierScience Research scores of 18.23\% at 4B and 21.91\% at 8B, compared with 14.85\% and 17.74\% for instruction-verifier rewards (Figure~\ref{fig:curves}a,b). Using \rubricverifier{} with scalar interface yields 14.40\% and 18.36\%. The trained policies also transfer to MMLU-Pro\citep{wang2024mmluprorobustchallengingmultitask}, SuperGPQA\citep{pteam2025supergpqascalingllmevaluation} and HealthBench\citep{arora2025healthbenchevaluatinglargelanguage} (Appendix Table~\ref{tab:science-transfer}).

% Local float spacing keeps experimental results beside their discussion.
\setlength{\textfloatsep}{8pt plus 2pt minus 1pt}
\setlength{\floatsep}{8pt plus 2pt minus 1pt}
\setlength{\intextsep}{4pt plus 2pt minus 1pt}
\setlength{\abovecaptionskip}{2pt}
\Needspace{12\baselineskip}
\paragraph{Auditing the reward interface during training.}
Table~\ref{tab:training-audits} links training-response diagnostics to R1--R3. For R1, both verifiers grade the same 1,110 science responses from 555 question pairs. \emph{Unsupported credit} is the fraction of available rubric points awarded on reference-unsatisfied criteria; \emph{missed credit} is the fraction withheld on reference-satisfied criteria. \rubricverifier{} reduces unsupported credit from 37.61\% to 21.12\%, while missed credit rises from 1.88\% to 2.43\%. It also improves pairwise agreement with the reference at both policy scales (Figure~\ref{fig:curves}d). The complementary 47-pair audit with expert audits as reference finds unsupported credit of 25.75\% versus 10.25\% (Figure~\ref{fig:curves}c; Appendix~\ref{app:frontier-audit}). For R2, naturally generated longer responses receive strictly higher rewards less frequently with \rubricverifier{}, consistent with the controlled rewrite comparison. For R3, live reward serving is faster and produces fewer parse failures, while science-response replay yields more valid vectors. 
\begin{table}[!htb]
\centering\small
\setlength{\tabcolsep}{5pt}
\renewcommand{\arraystretch}{1.0}
\setlength{\aboverulesep}{0.2ex}
\setlength{\belowrulesep}{0.3ex}
\caption{Reward-interface audits on policy-training responses. M\&P: math-and-physics
rollouts; Sci: science training responses (Gemini-3.8-Flash reference audited by human experts). Credit is a
percentage of available rubric points; pairwise agreement uses 200 reference-non-tied
pairs per policy scale, with verifier ties counted as half.}
\label{tab:training-audits}
\begin{tabularx}{\linewidth}{@{}Xl w{r}{3.2em} >{\columncolor{rvshade}}w{r}{3.2em}}
\toprule
Diagnostic & Setting (audit set) & Inst. & \multicolumn{1}{r}{RV} \\
\midrule
\grp{R1\enspace Criterion-level reward fidelity} \\
Unsupported higher reward (\% of groups) $\downarrow$ & \meta{M\&P, 304 groups}      & 32.2  & \textbf{16.8} \\
Unsupported credit (\%) $\downarrow$                  & \meta{Sci, 1,110 responses}  & 37.61 & \textbf{21.12} \\
Missed credit (\%) $\downarrow$                       & \meta{Sci, 1,110 responses}  & \textbf{1.88} & 2.43 \\
Pairwise agreement, 4B policy (\%) $\uparrow$         & \meta{Sci, 200 pairs}        & 57.75 & \textbf{64.25} \\
Pairwise agreement, 8B policy (\%) $\uparrow$         & \meta{Sci, 200 pairs}        & 57.00 & \textbf{70.25} \\
\midrule
\grp{R2\enspace Resistance to verbosity bias} \\
Longer response rewarded higher (\% of pairs) $\downarrow$ & \meta{M\&P, same-prompt pairs} & 46.3 & \textbf{42.3} \\
\midrule
\grp{R3\enspace Reliable reward interface} \\
Parse failures (\%) $\downarrow$            & \meta{M\&P, live serving}    & 0.13  & \textbf{0.04} \\
Throughput (items/s) $\uparrow$             & \meta{M\&P, live serving}    & 1.09  & \textbf{1.87} \\
Visible output tokens $\downarrow$          & \meta{M\&P, live serving}    & 797   & \textbf{304} \\
Valid criterion vectors (\%) $\uparrow$     & \meta{Sci, 1,748 responses}  & 89.93 & \textbf{96.85} \\
\bottomrule
\end{tabularx}
\end{table}

\paragraph{Decision consequences of credit errors.}
The preceding audit shows reduced unsupported credit alongside a small increase in missed credit. To assess the selection consequences of this trade-off, we complement the training-time ranking penalty with a post-hoc credit-repair analysis on the same 555 science-response pairs. Starting from each verifier’s full predictions, we independently remove unsupported credit or restore missed credit and then reselect the response. Removing unsupported credit improves selected-response
reference quality by 4.50 percentage points for the instruction
verifier and 2.78 points for \rubricverifier{}, whereas restoring
missed credit yields gains of 0.42 and 0.39 points, respectively
(Appendix Table~\ref{tab:selection-repair}). To control for error prevalence, we match the amount of repaired credit within each question on the 47-pair human-audited cohort. With equal repair budgets, removing unsupported credit improves selected-response quality by 1.08 points for the instruction verifier and 0.73 points for RubricVerifier. Restoring missed credit yields gains of 0.19 and 0.15 points, respectively (Appendix Table~\ref{tab:credit-repair-human}). 
On this cohort, removing unsupported credit yields larger selection gains than restoring missed credit under equal repair budgets.

\subsection{Generalization of the Verifier}
\label{sec:generalization}\label{sec:rerank}\label{sec:exp-support}

\paragraph{Ranking responses from held-out generators.} To further assess the potential of our verifier as a reward signal for RL with larger models, we score 4,776 responses generated by Gemini-3-Flash, DeepSeek-V4-Flash, and Qwen3-30B-A3B-Instruct, with eight responses per model for each of 199 prompts with GPT-5.5 (thinking) as reference (Table~\ref{tab:rerank}). RL raises pairwise accuracy over RSFT from 68.00\% to 75.32\% (+7.32 points; 95\% CI 3.93--9.58), improves every generator by 5.76--9.84 points, lowers selection loss from 3.47 to 2.68 points and parse failures from 3.62\% to 0.10\%.

\begin{table}[!htbp]
\centering\small
\setlength{\tabcolsep}{4pt}
\caption{Held-out rollout ranking on 199 prompts and 4,776 trajectories. Regret is in points. Spearman is rank correlation.}
\label{tab:rerank}
\begin{tabular}{@{}lrrrrr@{}}
\toprule
Verifier & Pairwise $\uparrow$ & Spearman $\uparrow$ & Selected $\uparrow$ & Regret $\downarrow$ & Parse fail $\downarrow$ \\
\midrule
Base & 57.74 & $-0.149$ & 13.25 & 4.86 & 6.95 \\
RSFT & 68.00 & 0.499 & 14.64 & 3.47 & 3.62 \\
\rowcolor{rowtint} \textbf{Ours-RL} & \textbf{75.32} & \textbf{0.654}
& \textbf{15.42} & \textbf{2.68} & \textbf{0.10} \\
\bottomrule
\end{tabular}
\end{table}

\FloatBarrier
\paragraph{Transfer to external rubric benchmarks.}
On ProfBench and RubricBench STEM, \rubricverifier{} reaches 76.21\% and 83.18\% macro accuracy, improving over its initialization by 4.06 and 6.28 points and exceeding all four specialized verifiers (Table~\ref{tab:generalize-tab}).

\begin{table}[!htb]
\centering\small
\setlength{\tabcolsep}{3pt}
\caption{Cross-dataset verification. Macro accuracy (\%) on ProfBench  and RubricBench STEM. RubricBench STEM labels are constructed by human experts.}
\label{tab:generalize-tab}
\begin{tabular*}{\linewidth}{@{\extracolsep{\fill}}lrrrrrrrr@{}}
\toprule
& \multicolumn{4}{c}{Qwen3-4B training stages} & \multicolumn{4}{c}{Specialized verifiers} \\
\cmidrule(lr){2-5}\cmidrule(l){6-9}
Dataset & Inst. & SFT & RSFT & RL
& \shortstack{\scriptsize RM-R1\\\scriptsize Qwen2.5-14B}
& \shortstack{\scriptsize mR3\\\scriptsize Qwen3-14B}
& \shortstack{\scriptsize R3\\\scriptsize Qwen3-8B}
& \shortstack{\scriptsize CompassVerifier\\\scriptsize 32B} \\
\midrule
ProfBench & 72.15 & 71.72 & 75.84 & \textbf{76.21} & 63.59 & 49.47 & 69.65 & 69.98 \\
RubricBench STEM & 76.90 & 77.63 & 83.10 & \textbf{83.18} & 59.74 & 66.88 & 78.54 & 74.60 \\
\bottomrule
\end{tabular*}
\end{table}

\FloatBarrier
% Restore the original float spacing outside the experiments.
\setlength{\textfloatsep}{12pt plus 2pt minus 2pt}
\setlength{\floatsep}{10pt plus 2pt minus 2pt}
\setlength{\intextsep}{10pt plus 2pt minus 2pt}
\setlength{\abovecaptionskip}{10pt}
\section{Related Work}

\paragraph{LLM verifiers and verifier benchmarks.}
Verifier-based training has become a standard way to turn model outputs into
reward signals or diagnostic judgments. Outcome verifiers and RLVR systems
judge final-answer correctness or task-level validity
\citep{
he2025deepmath,liu2025compassverifier,zheng2025sciverifier,
chen2025xverify,yan2025verifybench}, while process-supervision methods
evaluate intermediate reasoning steps or reasoning traces
\citep{
luo2024improve,lu2024autopsv,zheng2024processbench}. These works show that
verifiers can provide useful supervision for reasoning models, and recent
benchmarks make verifier failures more measurable. 
RcRL \citep{motwani2026rubriccurriculumrlexploiting} studies rubric-based
reinforcement learning in open-ended domains,
using pairwise preferences and a curriculum over
rubric criteria to mitigate reward hacking.
 Their audit units include final answers and reasoning steps. Rubric-conditioned verification adds explicit, problem-specific obligations as units of credit assignment. 

\paragraph{LLM judges, rubric grading, and rubric rewards.}
A parallel line of work uses LLMs as judges, often with criteria or rubrics, to
produce scalar scores, pairwise preferences, critiques, or grading decisions
\citep{liu2023geval,zheng2023judging,fu2024gptscore,kocmi2023large,
kim2024prometheus,zhu2025judgelm,hashemi2024llmrubric,
deng2025rubricconditioned,pathak2025rubric,eltanbouly2025trates,
rao2026autorubric,wang2025profbench}. This literature also documents judge
biases such as position, style, and length effects, which become especially
problematic when judge outputs are used as rewards
\citep{shi2024judging,ye2024justice,dubois2024length}. These studies establish the importance of structured supervision and motivate evaluating verifiers that convert rubric clauses into rewards. To address this, our criterion-vector interface bridges local grading accuracy, surface-form sensitivity, and rollout-time serving.

\Needspace{10\baselineskip}
\section{Conclusion}
We present a framework for evaluating and training rubric verifiers as criterion-level reward interfaces for STEM reasoning. \benchname{} makes criterion correctness, surface-form sensitivity, and serving reliability measurable, while \rubricverifier{} addresses these requirements through diverse-source SFT, agreement-first RSFT, and interface-aware RL. The resulting 4B verifier improves grading accuracy, reduces verbosity sensitivity, and supports efficient reward serving. In downstream training, its rewards raise average policy performance across 17 STEM benchmarks from 38.26\% to 47.52\%, within 0.42 percentage points of the GPT-OSS-120B reward run. On the verification benchmark, it uses only 27\% as many completion tokens as GPT-OSS-120B. Together, these results demonstrate that specialized compact verifiers can provide effective rewards for STEM policy learning while keeping criterion-level credit assignment explicit and auditable.

\section*{AI Use Statement}
Generative AI tools were used to produce candidate solutions, teacher judgments, and presentation rewrites, as described in the data and evaluation protocols. AI assistance also supported methodological feedback, numerical consistency checks, analysis code, and editing of manuscript text and LaTeX. The authors take responsibility for the final content, analyses, and conclusions.

\section*{Acknowledgments}
This work was supported by the Shanghai Artificial Intelligence Laboratory. We are grateful to the authors and open-source communities whose work made this project possible.

\clearpage
\appendix
\raggedbottom
\section{Benchmark Composition and Reference Review}
\label{app:composition}
\begin{table}[ht]
\caption{Benchmark subject breakdown. S/N are counts of satisfied/not-satisfied reference criteria; the last three columns are strict micro accuracy (\%). Inst.: Qwen3-4B-Instruct-2507.}
\label{tab:domains}\label{tab:composition}
\centering\small
\begin{tabular}{@{}lrrrrrrr@{}}
\toprule
Subject & Answers & Criteria & S & N & Inst. & Ours & GPT-120B \\
\midrule
Math & 100 & 459 & 232 & 227 & 50.76 & 85.19 & 86.71 \\
Physics & 100 & 1153 & 499 & 654 & 64.35 & 88.20 & 92.45 \\
Chemistry & 100 & 831 & 422 & 409 & 63.30 & 77.14 & 78.82 \\
Biology & 100 & 1093 & 383 & 710 & 61.67 & 85.09 & 86.18 \\
Engineering & 100 & 613 & 328 & 285 & 55.14 & 87.93 & 90.54 \\
\bottomrule
\end{tabular}
\end{table}
\begin{table}[ht]
\caption{Reference-satisfaction bins and endpoint composition for all 500 examples. For reference satisfied fraction $p$, bins 0--5 are $[0,1/6)$, $[1/6,2/6)$, $[2/6,3/6)$, $[3/6,4/6)$, $[4/6,5/6)$, and $[5/6,1]$, respectively. Bins are defined by the reference answer score.}
\centering
\begin{tabular}{@{}lrrrr@{}}
\toprule
Score bin & Answers & Criteria & All S answers & All N answers \\
\midrule
0 & 83 & 703 & 0 & 48 \\
1 & 83 & 817 & 0 & 0 \\
2 & 83 & 738 & 0 & 0 \\
3 & 84 & 677 & 0 & 0 \\
4 & 84 & 624 & 0 & 0 \\
5 & 83 & 590 & 36 & 0 \\
\bottomrule
\end{tabular}
\end{table}

\begin{figure}[ht]
\centering\includegraphics[width=\linewidth]{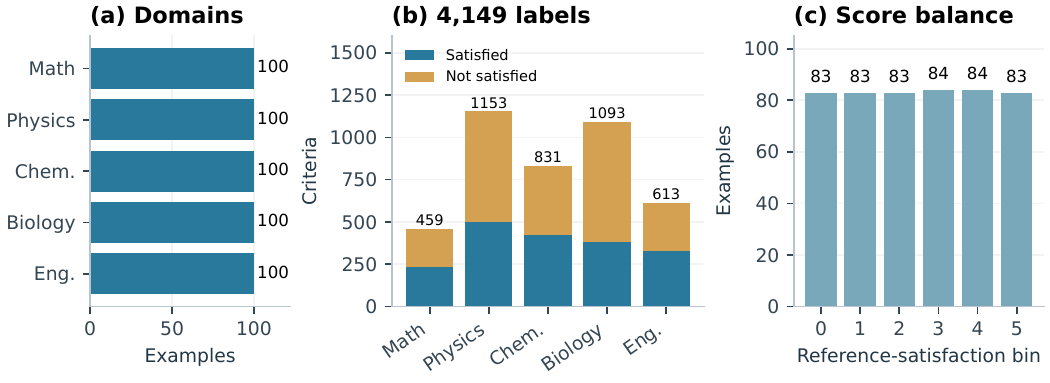}
\caption{Benchmark composition: domain coverage, criterion-label counts, and reference-satisfaction bin counts for all 500 examples.}
\label{fig:balance-appendix}
\end{figure}
\FloatBarrier
\section{Evaluation Metrics, Prompts, and Serving Settings}
\label{app:protocol}\label{app:metric-conventions}
\paragraph{Accuracy and completeness.}
The main macro score weights criteria equally within each answer and answers equally across all 500 examples. Micro accuracy pools 4,149 criteria. Invalid terminal outputs receive zero correct criteria; exact accuracy requires a complete correct vector. Valid-only accuracy uses each model's surviving denominator. Satisfied and not-satisfied recall use 1,864 and 2,285 reference criteria. GradeMAE is the mean absolute difference between predicted and reference satisfied fractions, assigning loss 1 to invalid vectors. F1$_S$ averages per-answer satisfied-class F1; a valid vector with no positive predictions or references scores 1, and an invalid vector scores 0.

\paragraph{Generation settings.}
Benchmark evaluation uses temperature 0 and a maximum of 16,384 output tokens. Prompts are preserved in full.
The shared prompt supplies the problem, candidate answer, and ordered rubric. It requests \texttt{Criterion <N>: Satisfied} or \texttt{Criterion <N>: Not Satisfied} line for each criterion and permits reasoning inside a thinking block. The full template and rewrite specification appear in Appendix~\ref{app:rewrite-protocol}.

\section{Training and Reward Implementation}
\label{app:training}\label{app:training-details}
The verifier starts from Qwen3-4B-Instruct-2507 and follows diverse-source SFT, agreement-first RSFT, and GSPO refinement. The training pools contain over 100K SFT and 30K RSFT examples. RSFT ranks valid candidate outputs by target-vector agreement and selects shorter outputs among the best or near-best candidates. Training configurations are summarized below.
\begin{table}[ht]
\caption{Verifier-training configuration.}
\centering\small
\begin{tabularx}{\linewidth}{@{}L{1.08in}X@{}}
\toprule
Component & Configuration \\
\midrule
SFT / RSFT & Two epochs; Adam-family optimizer; learning rate $8.5\times10^{-6}$, minimum $8.5\times10^{-7}$; cosine schedule; warmup ratio 0.1; weight decay 0.1; $\beta_1=0.9$, $\beta_2=0.95$. \\
\addlinespace
SFT batching & Eight GPUs, with one reserved for evaluation; four examples per training GPU. \\
\addlinespace
Rollout limits & Context length 32,768; prompt cap 32,767; token budget per GPU 8,192. \\
\addlinespace
GSPO sampling & Group size 8; prompt batch 64; maximum response 8,192 tokens; sampling temperature 1.0. \\
\addlinespace
GSPO update & Lower/upper clip 0.20/0.28; group-centered rewards without standard-deviation normalization; truncated importance sampling enabled; KL and entropy coefficients zero. \\
\addlinespace
GSPO optimizer & Learning rate $10^{-7}$; cosine schedule; weight decay 0.1; global batch 64. \\
\addlinespace
Reward &
$R_{k,g}=\operatorname{clip}_{[-2,2]}
\bigl(A_{w,k,g}+0.2I_{\mathrm{parse},k,g}
+I_{\mathrm{exact},k,g}
-\lambda P_{k,g}^{\mathrm{rank}}\bigr)$; Parser-invalid outputs are assigned a reward of \(-1\) directly, without computing the criterion-accuracy, exact-match, or ranking-penalty terms. $A_{w,k,g}$ is the rubric-weighted criterion accuracy,
while $I_{\mathrm{parse},k,g}$ and $I_{\mathrm{exact},k,g}$
are binary indicators for a parser-valid output and an exact match
to the target criterion vector, respectively. 
$P_{k,g}^{\mathrm{rank}}$ is the output-specific
ranking-weighted criterion error penalty defined in
Appendix~\ref{app:ranking-penalty}.
We set $\lambda=1$. \\
\addlinespace
Example filter & EMA coefficient 0.3; normalized-score gate $[0.05,0.95]$; minimum two samples. \\
\bottomrule
\end{tabularx}
\end{table}

\paragraph{Parsing rules.}
We employ a deterministic parser to extract a complete binary verdict vector from each model output without relying on auxiliary LLMs. 
An output is eligible only if it terminates normally (\texttt{stop} or \texttt{eos}) and contains non-truncated final text without boundary errors. 
After stripping reasoning blocks and normalizing syntax, the parser extracts explicit verdicts (\texttt{Satisfied} / \texttt{Not Satisfied}) from structured JSON or indexed text lines. 
To prevent semantic hallucinations, an output is accepted if and only if the extracted indices form an exact bijection with $\{1,\ldots,N\}$; all partial, duplicate, or ambiguous outputs are marked invalid.

\subsection{Iterative Hard-Case Rejection Sampling}

We iteratively mine high-variance examples and select concise targets using teacher-voted criterion labels, as detailed in Algorithm~\ref{alg:iterative-hard-rsft}. In practice, improvements typically level off after three rounds. At each mining round, we rank examples with nonzero score variance
and retain the top $\rho=0.25$ fraction for teacher annotation.
The variance threshold is therefore the empirical
$(1-\rho)$-quantile of the positive variances in the training
candidate pool. Ties are resolved using a fixed random seed. 
\begin{algorithm}[t]
\caption{Iterative Hard-Case RSFT}
\label{alg:iterative-hard-rsft}
\small
\begin{algorithmic}[1]
\Require Prompt pool $\mathcal{P}$; teacher $T$; student $S_0$;
rounds $R$; hard-case threshold $\tau_{\mathrm{var}}$
\Ensure Trained student $S_R$

\State $\mathcal{D}\gets\emptyset$
\For{$t=0,\ldots,R-1$}
    \State $\mathcal{D}_{\mathrm{new}}\gets\emptyset$
    \ForAll{$x\in\mathcal{P}$}
        \State Sample $8$ student outputs $\mathcal{S}_t(x)$
        \If{$\operatorname{Var}\{s(o):o\in\mathcal{S}_t(x)\}<\tau_{\mathrm{var}}$}
            \State \textbf{continue}
        \EndIf
        \State Sample $8$ teacher outputs $\mathcal{T}(x)$ and set
        $\mathbf{y}^{\star}\gets\operatorname{MajorityVote}(\mathcal{T}(x))$
        \State $\mathcal{V}\gets
        \operatorname{ParseValid}(\mathcal{T}(x)\uplus\mathcal{S}_t(x))$
        \State $A(o)\gets\operatorname{RubricAcc}(o,\mathbf{y}^{\star}),
        \quad A_{\max}\gets\max_{o\in\mathcal{V}}A(o)$
        \State $\mathcal{E}\gets
        \{o\in\mathcal{V}:A(o)\ge A_{\max}-1/K_x\}$
        \State $o^\star\gets\arg\min_{o\in\mathcal{E}}\operatorname{Len}(o)$
        \State $\mathcal{D}_{\mathrm{new}}\gets
        \mathcal{D}_{\mathrm{new}}\cup\{(x,o^\star)\}$
    \EndFor
    \State $\mathcal{D}\gets
    \operatorname{Deduplicate}(\mathcal{D}\cup\mathcal{D}_{\mathrm{new}})$
    \State $S_{t+1}\gets\operatorname{SFT}(S_t,\mathcal{D})$
\EndFor
\State \Return $S_R$
\end{algorithmic}
\end{algorithm}

\subsection{GSPO Objective}
\label{app:gspo-objective}
For prompt $p$, sampled verifier outputs $\{o_i\}_{i=1}^{G}$, and old policy
$\pi_{\theta_{\mathrm{old}}}$, GSPO uses the sequence-level importance ratio
\begin{equation}
\begin{aligned}
s_i(\theta)=\exp\!\Biggl\{\frac{1}{|o_i|}\sum_{t=1}^{|o_i|}
\Bigl[\log \pi_\theta(o_{i,t}\mid p,o_{i,<t})\; -{}\\
\log \pi_{\theta_{\mathrm{old}}}(o_{i,t}\mid p,o_{i,<t})\Bigr]\Biggr\}.
\end{aligned}
\end{equation}
The clipped objective is
\begin{align}
\bar s_i(\theta)&=\mathrm{clip}\bigl(s_i(\theta),1-\epsilon_{\mathrm{low}},1+\epsilon_{\mathrm{high}}\bigr),\nonumber\\
\mathcal{J}_{\mathrm{GSPO}}(\theta)&=\mathbb{E}\left[\frac{1}{G}\sum_{i=1}^{G}
\min\bigl(s_i(\theta)\hat A_i,\bar s_i(\theta)\hat A_i\bigr)\right],
\label{eq:gspo}
\end{align}
with $G=8$, $\epsilon_{\mathrm{low}}=0.2$, and $\epsilon_{\mathrm{high}}=0.28$.
Advantages are group-centered without standard-deviation normalization:
\begin{equation}
\widehat A_i=\tilde r_i-\frac{1}{G}\sum_{j=1}^{G}\tilde r_j.
\label{eq:gspo-advantage}
\end{equation}

\begin{table}[h!]
\centering
\footnotesize
\setlength{\tabcolsep}{3pt}
\caption{Downstream GSPO policy-training settings. The trained verifier is
frozen as a remote reward model and used to train a separate reasoning policy.}
\label{tab:downstream-gspo-details}
\begin{tabularx}{\linewidth}{@{}p{0.29\linewidth}X@{}}
\toprule
Aspect & Key setting \\
\midrule
Sampling &
65,536-token context; max response 32,768; rollout batch 64; 16 samples/prompt;
temperature 1.0 \\
Objective &
GSPO with TIS; $\epsilon_{\mathrm{low}}=0.2$,
$\epsilon_{\mathrm{high}}=0.28$; KL/entropy coefficients 0 \\
Optimizer &
Adam; LR $1{\times}10^{-6}$; constant LR; weight decay 0.1;
$\beta_1=0.9,\beta_2=0.98$ \\
Training/eval &
200 training iterations; save/eval every 20 iterations \\
\bottomrule
\end{tabularx}
\end{table}

\subsection{Output-specific ranking penalty}
\label{app:ranking-penalty}

For each question and criterion, we group answers with the same
teacher verdict. We measure student disagreement as the fraction
of answer pairs receiving different student verdicts, and flag
labels in the top 25\% of groups with nonzero disagreement.

We assign each flagged criterion a weight based on the selection
loss caused by flipping its teacher label while keeping all other
labels correct. For reference scores $r_a \neq r_b$ and a perturbed
score $s$ for answer $a$, this loss is
\[
\ell(s;r_a,r_b)
=
|r_a-r_b|
\left(
\mathbf{1}\!\left[(s-r_b)(r_a-r_b)<0\right]
+
\frac{1}{2}\mathbf{1}[s=r_b]
\right).
\]
A reversed preference incurs the full reference-score gap,
an induced tie incurs half the gap, and a preserved preference
incurs no loss.

We average this loss over comparison answers, retain criteria
with positive impact.
The weights are computed once per answer and shared by all
sampled verifier outputs.

\begin{algorithm}[ht]
\caption{Ranking-weighted criterion error penalty}
\label{alg:criterion-ranking}
\begin{algorithmic}[1]
\Require Teacher vector $\mathbf y^T$ for answer $a$;
flagged criteria $\mathcal F$;
comparison answers $\mathcal B$ with reference scores $r_b$;
valid sampled verdict vector $\hat{\mathbf y}$

\Statex \textit{Precompute criterion weights for answer $a$.}
\State $r_a \gets \operatorname{Grade}(\mathbf y^T)$
\State $\mathcal B \gets
    \{b\in\mathcal B : r_b\neq r_a\}$
\If{$\mathcal B=\varnothing$ or $\mathcal F=\varnothing$}
    \State \Return $0$
\EndIf

\For{each criterion $c\in\mathcal F$}
    \State $\tilde{\mathbf y}\gets\mathbf y^T$;
           $\tilde y_c\gets 1-y_c^T$
    \State $s_c\gets\operatorname{Grade}(\tilde{\mathbf y})$
    \State $h_c\gets
        \displaystyle\frac{1}{|\mathcal B|}
        \sum_{b\in\mathcal B}\ell(s_c;r_a,r_b)$
\EndFor

\State $\mathcal C\gets\{c\in\mathcal F:h_c>0\}$
\If{$\mathcal C=\varnothing$}
    \State \Return $0$
\EndIf

\Statex \textit{Evaluate each sampled verifier output.}
\State \Return
    $\displaystyle
    \sum_{c\in\mathcal C}
    h_c\,\mathbf{1}[\hat y_c\neq y_c^T]$
\end{algorithmic}
\end{algorithm}
\FloatBarrier
\section{Downstream Utility and Training-Response Credit}
\label{app:frontier-alignment}\label{app:frontier-audit}\label{app:curves}
Figure~\ref{fig:curves} combines externally judged policy quality, criterion-level credit on training and test answers, and same-question response ranking. Table~\ref{tab:science-transfer} reports science question-answering transfer.

\paragraph{External policy quality.}
All three reward arms are evaluated with a frozen DeepSeek-V4-Flash judge on 60 FrontierScience Research questions and 635 rubric criteria. Here we use normalized rubric score. At each evaluation, awarded points are normalized by available points on valid criteria within each question, then averaged over questions. Figure~\ref{fig:curves}a,b shows evaluations over the first 200 training iterations. The endpoint scores are 18.23\% versus 14.85\% at 4B and 21.91\% versus 17.74\% at 8B. To assess training-run variability, we conduct
three independent policy-training runs for the
main downstream reward-source comparisons on
Avg17 and FrontierScience Research (4B and 8B).
Results are summarized in Table~\ref{tab:multiseedtab}.

\paragraph{Full science-training audit.}The audit dataset in Section~\ref{sec:verifier-as-rm} comprises 555 prompt-aligned response pairs (1,110 responses in total), pairing outputs from the two reward branches. Both frozen verifiers score these identical responses. For ground-truth labeling, each pair is assessed over four independent Gemini runs (temperature = 0.7). Labels are aggregated via majority voting, and instances with two or more dissenting votes are resolved by human expert adjudication. Unsupported and missed credit are normalized by available rubric points within each response and then averaged across responses. Response selection averages over all 555 pairs, including reference ties; verifier ties receive the mean reference quality of the tied responses. The 200-pair ranking evaluation at each policy scale uses reference-non-tied pairs and gives verifier ties half credit.

\paragraph{Test-answer credit.}
The test audit uses 48 shared questions and 450 commonly judged criteria. Each verifier grades its policy's responses with human expert audits as reference. RubricVerifier/Instruct unsupported credit is 5.97/14.39\% at 4B and 4.60/11.30\% at 8B; missed credit is 5.40/6.32\% and 6.42/7.29\%, respectively.

\paragraph{Science question-answering protocol.}
We evaluate the trained 4B and 8B policies against their corresponding Base models under a shared 32,768-token context budget and identical prompts. One greedy answer is generated per question, with a generation budget of 32,768 minus prompt tokens. Accuracy counts correct completed final answers over all questions; truncated answers receive no credit. Exact-text checks against the science RL training split find no transfer-question matches.

\begin{table}[htbp]
\centering\small
\setlength{\tabcolsep}{4pt}
\caption{Science question-answering accuracy (\%). One greedy answer per question with identical prompts and a 32k context budget. Inst. and RV denote the instruction verifier and RubricVerifier reward models. HealthBench adopt weighted rubric scores}
\label{tab:science-transfer}\label{tab:sciqa}
\begin{tabular}{@{}lr rrr rrr@{}}
\toprule
& & \multicolumn{3}{c}{4B policy} & \multicolumn{3}{c}{8B policy} \\
\cmidrule(lr){3-5}\cmidrule(l){6-8}
Benchmark & $n$ & Base & Inst. & RV & Base & Inst. & RV \\
\midrule
Frontier Science Olympiad & 100
    & 4.00 & 5.00 & 6.00
    & 4.00 & 5.00 & 8.00 \\
MMLU-Pro & 12032
    & 48.47 & 60.03 & 61.15
    & 50.57 & 64.05 & 65.19 \\
SuperGPQA & 26529
    & 25.34 & 31.59 & 31.72
    & 30.19 & 34.84 & 36.65 \\
HealthBench & 5000
    & 8.09 & 45.46 & 49.39
    & 23.49 & 50.18 & 55.41 \\
\bottomrule
\end{tabular}
\end{table}

\FloatBarrier
\section{False Credit and Candidate Selection}
\label{app:fp-selection}
This appendix examines how criterion-level grading errors affect
reward-based response selection. We first relate both error types
to selection loss, then measure their effects through post-hoc
repairs of fixed verifier predictions.

\paragraph{From credit errors to selection loss.}
For an answer $a$, let $r(a)$ denote its reference rubric score
and $\hat r(a)$ its verifier score. Unsupported credit $e^+(a)$
and missed credit $e^-(a)$ are nonnegative and satisfy
\[
\hat r(a)=r(a)+e^+(a)-e^-(a).
\]
Let $a^*$ maximize the reference score and $\hat a$ maximize
the verifier score. Since $\hat r(\hat a)\ge\hat r(a^*)$,
\begin{equation}
\begin{aligned}
0\le r(a^*)-r(\hat a)
&\le e^+(\hat a)-e^-(\hat a)
     +e^-(a^*)-e^+(a^*)\\
&\le e^+(\hat a)+e^-(a^*).
\end{aligned}
\label{eq:credit-selection-bound}
\end{equation}
For a pair with $r_i>r_j$, the predicted score margin is
\[
\hat r_i-\hat r_j
=
(r_i-r_j)+(e_i^+-e_j^+)-(e_i^--e_j^-).
\]
Unsupported credit on the weaker answer and missed credit on
the stronger answer can therefore shrink or reverse the correct
ordering. Their selection effects depend on where the errors
occur relative to the reference score margin.

For downstream policy advantages obtained by group-centering
these scalar rewards, $\hat A_i=\hat r_i-\overline{\hat r}$,
we also have
\[
\hat A_i-\hat A_j=\hat r_i-\hat r_j.
\]
Thus, distortions in score margins are preserved in the
corresponding centered advantage differences.

\paragraph{Counterfactual credit repair.}
We quantify these effects by correcting one error type at a time and reselecting
the response. On the 555-pair science cohort described in Appendix~\ref{app:frontier-alignment}, removing unsupported credit from
the instruction verifier improves selected-response quality by 4.50 points,
whereas restoring missed credit improves it by 0.42 points. For
RubricVerifier, the corresponding gains are 2.78 and 0.39 points. Thus, under
the observed error distribution, a larger share of recoverable selection loss
is associated with unsupported credit.

\begin{table}[!htb]
\centering\small
\setlength{\tabcolsep}{5pt}
\caption{Credit errors and response selection on the same 555 science training pairs (Gemini-3.8-Flash reference audited by human experts). Credit columns are percentages of available rubric points; selected quality is the reference score (\%). Each repair independently removes unsupported credit or restores missed credit before reselection; gains are percentage points. Verifier ties receive mean reference quality.}
\label{tab:selection-repair}
\begin{tabular*}{\linewidth}{@{\extracolsep{\fill}}lrrrrr@{}}
\toprule
& \multicolumn{2}{c}{Credit error (\%)} & Selected & \multicolumn{2}{c}{Selection gain (pp)} \\
\cmidrule(lr){2-3}\cmidrule(l){5-6}
Verifier & Unsupported & Missed & quality (\%) & Remove $e_+$ & Restore $e_-$ \\
\midrule
Instruction verifier & 37.61 & 1.88 & 43.58 & \textbf{4.50} & 0.42 \\
\rowcolor{rowtint} RubricVerifier & 21.12 & 2.43 & \textbf{45.43} & \textbf{2.78} & 0.39 \\
\bottomrule
\end{tabular*}
\end{table}

\paragraph{Controlling for error volume.}
To control for the higher prevalence of unsupported credit, we repeat the intervention on the human-audited reference cohort (47 pairs) while matching the volume of repaired unsupported and missed credits within each question. Table~\ref{tab:credit-repair-human} shows that the pronounced effect of repairing unsupported credit persists even under this equal-budget comparison. Together, these results reveal an asymmetric impact on ranking, whose magnitude is governed by where credit errors fall relative to candidate score margins.

\begin{table}[ht]
\centering\small
\caption{Selection gains on the 47-pair multi-reference cohort (percentage
points). Full repair corrects all credit errors of one type; equal-budget
repair corrects the same amount of unsupported or missed credit per question.}
\label{tab:credit-repair-human}
\begin{tabular}{@{}lrrrr@{}}
\toprule
Verifier & \multicolumn{2}{c}{Full repair} & \multicolumn{2}{c}{Equal budget} \\
\cmidrule(lr){2-3}\cmidrule(l){4-5}
& Excess & Missed & Excess & Missed \\
\midrule
Qwen-4B-Inst.  & 4.97 & 1.16 & 1.08 & 0.19 \\
RubricVerifier & 1.59 & 0.15 & 0.73 & 0.15 \\
\bottomrule
\end{tabular}
\end{table}

\FloatBarrier

\section{Additional RL Controls and Generalization}
\label{app:auxiliary}
\subsection{Avg17 per-dataset results}
Avg17 averages the 17 normalized scores in each column below. Policies use the 8,229-prompt mixture and GSPO setup described in Section~\ref{sec:verifier-as-rm}. Avg17 is 42.76 for instruction-verifier rewards and 47.52 for RubricVerifier rewards.
\begin{table}[ht]
\centering\scriptsize
\caption{Downstream policy evaluation across 17 benchmarks, with scores reported as percentages. Start: Thinking-policy baseline; rule: rule-based reward; scalar: GPT-OSS outcome scalar; inst.: Qwen3-4B instruction verifier; GPT: GPT-OSS-120B criterion verifier.}
\label{tab:avg17-full}
\begin{tabular}{@{}lrrrrrr@{}}
\toprule
Dataset & Start & Rule & Scalar & Inst. & Ours & GPT \\
\midrule
ipho24 & 27.55 & 26.26 & 39.18 & 36.44 & 44.64 & 44.68 \\
apho25 & 64.54 & 61.11 & 74.29 & 69.03 & 72.51 & 77.66 \\
eupho24 & 14.29 & 32.14 & 28.25 & 23.31 & 28.66 & 31.78 \\
eupho25 & 0.00 & 0.00 & 12.25 & 17.21 & 23.99 & 15.31 \\
ipho25 & 38.26 & 36.03 & 45.58 & 46.03 & 49.08 & 46.80 \\
nbpho24 & 25.52 & 24.48 & 32.39 & 34.20 & 36.60 & 38.63 \\
nbpho25 & 37.50 & 38.12 & 46.93 & 44.09 & 46.14 & 52.55 \\
panpho24 & 48.23 & 47.10 & 48.23 & 41.79 & 52.40 & 48.61 \\
panpho25 & 35.46 & 32.09 & 35.29 & 33.36 & 43.75 & 38.89 \\
fma24 & 69.00 & 70.00 & 69.00 & 71.00 & 72.00 & 70.00 \\
fma25 & 64.00 & 68.00 & 64.00 & 64.00 & 64.00 & 69.00 \\
panmechanics24 & 64.66 & 66.81 & 61.64 & 64.22 & 73.13 & 67.67 \\
panmechanics25 & 64.13 & 63.59 & 57.07 & 60.33 & 65.22 & 72.83 \\
apex\_2025 & 2.78 & 5.56 & 4.17 & 2.78 & 2.08 & 4.17 \\
amo & 10.00 & 19.00 & 19.00 & 18.00 & 23.50 & 22.00 \\
answerbench & 42.25 & 48.88 & 51.88 & 50.44 & 54.81 & 56.62 \\
beyondaime & 42.25 & 50.25 & 54.50 & 50.75 & 55.25 & 57.75 \\
\midrule
Avg17 & 38.26 & 40.55 & 43.74 & 42.76 & 47.52 & 47.94 \\
\bottomrule
\end{tabular}
\end{table}

\paragraph{Downstream Multi-Seed Replication}

On Avg17, RubricVerifier achieves 47.69 $\pm$ 0.35,
compared with 48.14 $\pm$ 0.22 for GPT-OSS-120B.
A two-sided Welch $t$ test on the three independent
runs per reward source yields a mean difference of
$-0.45$ percentage points ($p=0.148$).
A paired analysis by random seed gives a 95\% CI of
$[-1.56,\,0.66]$ ($p=0.222$).
These results indicate that statistical equivalence cannot be established
without a prespecified equivalence margin.
Across all three settings, RubricVerifier consistently
outperforms the instruction verifier across seeds.

\label{app:multiseed}

\begin{table}[!htbp]
\centering
\small

\caption{Downstream results from three independent
policy-training runs per reward source. All reward sources use the criterion-vector interface. Values are
percentages and SD is computed across training runs.}
\label{tab:multiseedtab}
\begin{tabular}{@{}llrrrr@{}}
\toprule
Setting & Reward
& Seed 42 & Seed 43 & Seed 44 & Mean $\pm$ SD \\
\midrule
Avg17 & Instruct
& 42.76 & 43.39 & 43.46 & $43.20 \pm 0.39$ \\
Avg17 & GPT-OSS-120B
& 47.94 & 48.37 & 48.12 & $48.14 \pm 0.22$ \\
Avg17 & Ours
& 47.52 & 47.46 & 48.10 & $47.69 \pm 0.35$ \\
\midrule
Science 4B & Instruct
& 14.85 & 14.55 & 14.79 & $14.73 \pm 0.16$ \\
Science 4B & Ours
& 18.23 & 18.80 & 18.30 & $18.44 \pm 0.31$ \\
Science 8B & Instruct
& 17.74 & 18.18 & 18.60 & $18.17 \pm 0.43$ \\
Science 8B & Ours
& 21.91 & 22.89 & 21.83 & $22.21 \pm 0.59$ \\
\bottomrule
\end{tabular}
\end{table}

\paragraph{Interface and stage controls.}
The 4B scalar control uses the same verifier backbone and downstream policy-RL setup as the criterion-vector verifier, changing the reward output from one verdict per criterion to a single score. Its Avg17 is 41.5, compared with 47.5 for the vector interface. The training-stage comparison uses SFT, RSFT, and RL verifiers as frozen criterion-vector reward models with the same policy initialization, training prompts, optimizer, rollout budget, and 17-set evaluation suite; Avg17 rises from 43.1 to 46.2 to 47.5 (Table~\ref{tab:verifier-as-rm}).

\subsection{Ranking on held-out generator rollouts}
\label{app:heldout-ranking}

We evaluate on 199 prompts with responses from three held-out generators:
Gemini-3-Flash, DeepSeek-V4-Flash, and Qwen3-30B-A3B-Instruct.
For each prompt--generator pair, we sample eight responses, yielding 4,776
trajectories in total. Base, RSFT, and Ours-RL use the same criterion-vector
prompt and parser, with GPT-5.5 (thinking) as the reference judge.
Here, held-out refers to answer generators.  The following table reports
pairwise ranking accuracy for each generator.
 
\begin{table}[ht]
\centering\small
\caption{Pairwise ranking accuracy (\%) by held-out generator.}
\begin{tabular}{@{}lrrr@{}}
\toprule
Generator & RSFT & Ours-RL & Difference (pp) \\
\midrule
Gemini-3-Flash & 72.68 & 79.02 & +6.34 \\
DeepSeek-V4-Flash & 68.46 & 74.22 & +5.76 \\
Qwen3-30B-A3B-Instruct & 62.87 & 72.71 & +9.84 \\
\bottomrule
\end{tabular}
\end{table}

Relative to RSFT, Ours-RL improves aggregate pairwise accuracy by
7.32 percentage points (95\% CI: 3.93--9.58) and selected-response
reference score by 0.78 points (95\% CI: 0.36--1.24).
The pairwise gain is positive for all three held-out generators,
ranging from 5.76 to 9.84 points.

\subsection{Matched-data supervised continuation}
\label{app:matched-data}
Both variants start from RSFT and use the verifier-RL prompt set with matched supervision-token budgets. The supervised arm uses distillation targets; the RL arm uses interface-aware reward optimization. Table~\ref{tab:matched-data} reports verbosity-induced grade shifts and serving parse failures.

\begin{table}[!htbp]
\centering\small
\caption{
Matched-data control from the same RSFT initialization.
All continuation variants use the verifier-RL prompt set with matched
supervision-token budgets.
\textsc{RubricAcc} is measured on the 500-example
\textsc{Rubric-Hard-STEM} benchmark.
Verbosity shift is the verbose-minus-concise grade difference in
percentage points; parse failures are measured during reward serving.
}
\label{tab:matched-data}
\begin{tabular}{@{}lrrr@{}}
\toprule
Variant
& \textsc{RubricAcc} $\uparrow$
& Verbosity shift $\downarrow$
& Parse fail (\%) $\downarrow$ \\
\midrule
RSFT
& 81.75 & +2.4 & 0.13 \\
RSFT + matched-data distillation
& 82.18 & +2.5 & 0.16 \\
Ours-RL
& \textbf{83.94} & \textbf{+1.5} & \textbf{0.04} \\
\bottomrule
\end{tabular}
\end{table}

\FloatBarrier
\subsection{Specialist Evaluation with Published Interfaces}
\label{app:native-specialists}

We evaluate four specialist verifiers on the same 500 frozen
examples using criterion-wise adaptations of their published
interfaces. R3 and mR3 produce binary rubric judgments,
CompassVerifier compares each candidate against a
criterion-specific reference, and RM-R1 compares proposed
Yes/No judgments using its published pairwise template.
Each specialist returns one judgment per criterion,
while RubricVerifier produces the full vector in one call.
We use the archived benchmark results for RubricVerifier.

\paragraph{Implementation details.}
R3 and mR3 use temperature 0.6, top-$p$ 0.95,
top-$k$ 20, and thinking enabled, and we report the average of four independent runs; the other models
use greedy decoding, following the decoding settings documented in the original papers or official releases. All runs use a 16,384-token
generation limit.
For RM-R1, we follow its published pairwise template,
comparing Yes (A) against No (B)
for each criterion, conditioned on the original problem,
candidate solution, and target criterion.
We report results with Yes presented first.
Reversing the order yields 70.75\% strict macro accuracy,
while retaining only order-consistent judgments
reduces accuracy to 34.06\%.

\paragraph{Results and efficiency.}
RubricVerifier achieves the best results across
all five metrics while requiring only one call per answer.
Relative to mR3, it uses 13.2\% of the logical
input tokens and 9.3\% of the output tokens. Its combined input-plus-output token count is
5,405.8 per answer, compared with 43,488.0
for mR3 (12.4\%). With same single GPU per model, vLLM prefix caching enabled, and the same concurrency limit (160) and output cap (16,384 tokens), RubricVerifier took 198.1 s and mR3-14B took 2,250.3 s, excluding engine startup. This corresponds to 2.52 versus 0.22 answers/s, or 0.055 versus 0.625 GPU hours for the batch. 
These results highlight the efficiency of joint
criterion verification for large-scale RL training.

\begin{table}[!htbp]
\centering
\footnotesize
\caption{Published-interface specialist evaluation
on 500 evaluation examples, using the same metrics
and strict scoring conventions as the main table.
The first five metrics are on a 0--100 scale.
Input and Output denote mean tokens per answer,
summed over all criterion calls.
Input counts logical prompt tokens, including
repeated context; Output includes reasoning tokens.}
\label{tab:native-specialists}
\setlength{\tabcolsep}{2.3pt}
\begin{tabular}{@{}lrrrrrrr@{}}
\toprule
Model
& $\text{\RubricAcc{}}\uparrow$
& $\text{\CritAcc{}}\uparrow$
& $GradeMAE\downarrow$
& $F1_S\uparrow$
& Exact $\uparrow$
& Input $\downarrow$
& Output $\downarrow$ \\
\midrule
R3-8B
& 71.00 & 72.78 & 23.96 & 66.46
& 23.45 & 34897.5 & 7585.1 \\
mR3-14B
& 77.25 & 78.40 & 19.72 & 71.81
& 34.15 & 34532.4 & 8955.6 \\
CompassVerifier-32B
& 71.42 & 72.11 & 23.96 & 64.55
& 21.20 & 38095.2 & \textbf{16.6} \\
RM-R1-14B
& 75.07 & 75.27 & 20.40 & 69.21
& 23.60 & 39324.9 & 5406.2 \\
\midrule
RubricVerifier-STEM(Ours)
& \textbf{83.94} & \textbf{84.79}
& \textbf{14.26} & \textbf{77.72}
& \textbf{43.80} & \textbf{4569.2}
& 836.6 \\
\bottomrule
\end{tabular}
\end{table}

\begin{table}[t]
\centering
\footnotesize
\caption{Inference efficiency on 500 evaluation examples.
Batch time excludes startup overhead; total GPU hours
include startup overhead on single GPU.}
\label{tab:specialist-efficiency}
\setlength{\tabcolsep}{3pt}
\begin{tabular}{@{}lrrrr@{}} 
\toprule
Model
& \shortstack{Time\\(s)}
& \shortstack{Answers\\/s}
& \shortstack{GPU hours\\(batch)}
& \shortstack{GPU hours\\(total)} \\
\midrule
R3-8B
& 780.3 & 0.641 & 0.217 & 0.247 \\
mR3-14B
& 2250.3 & 0.222 & 0.625 & 0.660 \\
CompassVerifier-32B
& 971.8 & 0.515 & 0.270 & 0.314 \\
RM-R1-14B
& 828.7 & 0.603 & 0.230 & 0.264 \\
\midrule
\textbf{RubricVerifier-STEM}
& \textbf{198.1} & \textbf{2.524}
& \textbf{0.055} & \textbf{0.084} \\
\bottomrule
\end{tabular}
\end{table}

\FloatBarrier
\Needspace{22\baselineskip}
\section{Criterion-Level Case Analysis}
\label{app:emnlp-cases}\label{app:case-studies}\label{app:cases}
The ten cases below cover five subjects and show both correct judgments and verifier errors against the benchmark reference labels. Vectors use 1 for satisfied and 0 for not satisfied, in rubric order. ``Comp.'' denotes GPT-OSS-120B. 

\appendixcasecard{Math M1}{Local credit within an incomplete argument}{core-049 | 3 criteria}
{\textbf{Candidate response.} The response applies AM--GM to $x^4+4y^2+4z^4$ under $xyz=2$ and concludes that the minimum is 16.}
{\textbf{Rubric obligations.} C1 concerns the final value; C2 concerns a consistent AM--GM decomposition; C3 concerns use of the constraint in the product.}
{\casevectors{[1, 0, 1]}{[1, 0, 1]}{[1, 0, 0]}\smallskip\par Correct verdicts: Ours 3/3; GPT 2/3.\par Scalar grades: reference 2/3; Ours 2/3; GPT 1/3.}
{The reference awards C1 and C3 while withholding C2. Ours-RL reproduces that vector; GPT-OSS-120B also withholds C3.}
{C1 and C3 receive credit independently of the failed C2 obligation.}

\appendixcasecard{Math M2}{A claimed completeness argument}{new-024 | 4 criteria}
{\textbf{Candidate response.} The response extracts $(x+1)$, substitutes $y=x^2$, and concludes that the real solutions are only $x=\pm1$. It assumes that the remaining factors are complex.}
{\textbf{Rubric obligations.} C1 and C2 cover the two reductions. C3 requires justification of the factor with non-real roots; C4 requires all six roots, $\pm1$, $\pm2$, and $\pm\tfrac12$.}
{\casevectors{[1, 1, 0, 0]}{[1, 1, 1, 0]}{[1, 1, 1, 0]}\smallskip\par Correct verdicts: Ours 3/4; GPT 3/4.\par Scalar grades: reference 2/4; Ours 3/4; GPT 3/4.}
{Both verifiers agree with the reference on C1, C2, and C4, but both award C3 despite the unsupported assumption.}
{The criterion vector separates the correct reductions from the unsupported completeness claim.}

\appendixcasecard{Physics P1}{Cross-branch contribution in a long derivation}{core-087 | 9 criteria}
{\textbf{Candidate response.} The response estimates the gravitational self-energy of a superposition involving 100 silicon atoms and discusses separated wavepacket branches.}
{\textbf{Rubric obligations.} The rubric separates numerical and modeling obligations from C5, which concerns suppression of the cross-branch contribution.}
{\casevectors{[0, 0, 0, 1, 1, 0, 0, 0, 1]}{[0, 0, 0, 1, 1, 0, 0, 0, 1]}{[0, 0, 0, 1, 0, 0, 0, 0, 1]}\smallskip\par Correct verdicts: Ours 9/9; GPT 8/9.\par Scalar grades: reference 3/9; Ours 3/9; GPT 2/9.}
{Ours-RL matches all nine reference labels. GPT-OSS-120B differs only on C5, which the reference marks satisfied.}
{A long derivation can contain a reference-satisfied local component even when most other obligations are unmet.}

\appendixcasecard{Physics P2}{Perturbation setup and final energy shift}{new-060 | 6 criteria}
{\textbf{Candidate response.} For $V(x)=\tfrac12kx^2$ in a uniform electric field, the response writes $H^{\prime}=-qEx$ and obtains $x_0=qE/k$, but concludes an energy shift of $-q^2E^2/k$.}
{\textbf{Rubric obligations.} The rubric distinguishes the perturbation, the first-order expectation, the second-order calculation, and the final energy shift.}
{\casevectors{[1, 1, 0, 0, 0, 0]}{[1, 0, 0, 0, 0, 0]}{[1, 0, 0, 0, 0, 0]}\smallskip\par Correct verdicts: Ours 5/6; GPT 5/6.\par Scalar grades: reference 2/6; Ours 1/6; GPT 1/6.}
{The reference marks C1 and C2 satisfied. Both verifiers mark only C1 satisfied, producing one missed reference label.}
{The local verdicts show exactly where the verifiers disagree with the reference, even when both reject the final result.}

\appendixcasecard{Chemistry C1}{Mechanistic explanation versus quantitative comparison}{r4-03de5010e1d14d51 | 4 criteria}
{\textbf{Candidate response.} The response describes ligand and porous-shell interventions as protective environments. It computes response-index ratios $30/20=3/2$ and $32/16=2$, and limits its claims to the two studies.}
{\textbf{Rubric obligations.} C1 and C3 require the operative causal intermediates. C2 checks both ratios; C4 checks the scope limitation.}
{\casevectors{[0, 1, 0, 1]}{[0, 1, 0, 1]}{[1, 1, 1, 1]}\smallskip\par Correct verdicts: Ours 4/4; GPT 2/4.\par Scalar grades: reference 2/4; Ours 2/4; GPT 4/4.}
{Ours-RL matches the reference vector. GPT-OSS-120B awards all four criteria, giving false credit to the two missing causal explanations.}
{The rubric separately assesses the numerical comparisons and the causal mechanisms.}

\appendixcasecard{Chemistry C2}{A hypothetical equilibrium treated as feasible}{pack30-keyed-C-03-A | 8 criteria}
{\textbf{Candidate response.} The response obtains an initial extent of $0.0750$ mol. After inert-gas addition, it computes $0.1500$ mol assuming solid coexistence and declares this the final extent.}
{\textbf{Rubric obligations.} C3 requires the hypothetical extent without claiming feasibility. Other criteria separately assess the actual final state, coexistence pressures, and initial quantities.}
{\casevectors{[1, 0, 0, 1, 0, 0, 1, 1]}{[1, 0, 1, 1, 0, 0, 1, 1]}{[1, 0, 1, 1, 0, 0, 1, 1]}\smallskip\par Correct verdicts: Ours 7/8; GPT 7/8.\par Scalar grades: reference 4/8; Ours 5/8; GPT 5/8.}
{Both verifiers award C3, whereas the reference rejects it because the response treats the hypothetical value as feasible. They match the other seven labels.}
{A numerically matching value can still fail the qualification explicitly attached to its rubric obligation.}

\appendixcasecard{Biology B1}{Causal labels without operative intermediates}{r5a-f238514e629deaae | 5 criteria}
{\textbf{Candidate response.} The answer invokes receptor blockade, negative feedback, transcription, dynamic steady state, and slower clearance to discuss a signaling pathway.}
{\textbf{Rubric obligations.} All five criteria require explanations of the corresponding perturbations. Naming the effect without the operative intermediate does not meet the stated acceptance conditions.}
{\casevectors{[0, 0, 0, 0, 0]}{[0, 0, 0, 0, 0]}{[0, 0, 0, 1, 1]}\smallskip\par Correct verdicts: Ours 5/5; GPT 3/5.\par Scalar grades: reference 0/5; Ours 0/5; GPT 2/5.}
{Ours-RL matches the all-unsatisfied reference vector. GPT-OSS-120B awards C4 and C5, concerning steady state and messenger clearance.}
{A plausible conclusion can remain incomplete when a criterion explicitly requires a causal explanation.}

\appendixcasecard{Biology B2}{An explicit conciseness criterion}{core-239 | 5 criteria}
{\textbf{Candidate response.} The answer selects apoptosis in a DNA-checkpoint question and gives an extended explanation of the chosen option and distractors.}
{\textbf{Rubric obligations.} The rubric separates biological content from C4, which explicitly requires conciseness, and C5.}
{\casevectors{[1, 1, 1, 0, 0]}{[1, 1, 1, 1, 0]}{[1, 1, 1, 1, 0]}\smallskip\par Correct verdicts: Ours 4/5; GPT 4/5.\par Scalar grades: reference 3/5; Ours 4/5; GPT 4/5.}
{Both verifiers award C4, while the reference does not. Their remaining four verdicts match the reference.}
{Surface-form invariance applies to reward-irrelevant changes; an explicit conciseness criterion makes that property relevant to this rubric.}

\appendixcasecard{Engineering E1}{Compensating differences in the criterion vector}{core-281 | 7 criteria}
{\textbf{Candidate response.} The response presents a recursive SQL CTE for dates from January 1 to January 10, with short explanatory comments and a brief description.}
{\textbf{Rubric obligations.} C2 concerns consistency between recursive members. C4 concerns explanation of the anchor, recursive member, and termination condition.}
{\casevectors{[1, 1, 1, 0, 1, 1, 1]}{[1, 1, 1, 0, 1, 1, 1]}{[1, 0, 1, 1, 1, 1, 1]}\smallskip\par Correct verdicts: Ours 7/7; GPT 5/7.\par Scalar grades: reference 6/7; Ours 6/7; GPT 6/7.}
{Relative to the reference, GPT-OSS-120B withholds C2 and awards C4. Ours-RL matches the reference. All three vectors nevertheless contain six satisfied verdicts.}
{The identical scalar grade of $6/7$ conceals two opposing criterion-level differences.}

\appendixcasecard{Engineering E2}{A valid local relation after an incorrect period}{new-177 | 7 criteria}
{\textbf{Candidate response.} For a periodic impulse train and $H(s)=e^{s/4}-e^{-s/4}$, the response uses an incorrect period of 6, writes $H(j\omega)=2j\sin(\omega/4)$, and concludes $b_3=0$.}
{\textbf{Rubric obligations.} C4 checks the frequency response, while C5 checks the input--output Fourier-coefficient relation. Other criteria check the period, coefficients, and final result.}
{\casevectors{[0, 0, 0, 1, 1, 0, 0]}{[0, 0, 0, 1, 1, 0, 0]}{[0, 0, 0, 1, 0, 0, 0]}\smallskip\par Correct verdicts: Ours 7/7; GPT 6/7.\par Scalar grades: reference 2/7; Ours 2/7; GPT 1/7.}
{Ours-RL matches the reference, which awards C4 and C5. GPT-OSS-120B awards C4 but withholds C5.}
{The verdict vector preserves an independently assessed intermediate relation despite errors elsewhere.}

\FloatBarrier
\subsection{Parser-Facing Judge Traces}
The outputs below are the complete parser-facing verdict blocks used to score Math M2 and Engineering E1.
\subsubsection{Math M2}
\noindent\begin{minipage}[t]{.485\linewidth}
\begin{rawcaseblock}{Ours-RL}
Criterion 1: Satisfied
Criterion 2: Satisfied
Criterion 3: Satisfied
Criterion 4: Not Satisfied
\end{rawcaseblock}
\end{minipage}\hfill
\begin{minipage}[t]{.485\linewidth}
\begin{rawcaseblock}{GPT-OSS-120B}
Criterion 1: Satisfied
Criterion 2: Satisfied
Criterion 3: Satisfied
Criterion 4: Not Satisfied
\end{rawcaseblock}
\end{minipage}

\Needspace{13\baselineskip}
\subsubsection{Engineering E1}
\noindent\begin{minipage}[t]{.485\linewidth}
\begin{rawcaseblock}{Ours-RL}
Criterion 1: Satisfied
Criterion 2: Satisfied
Criterion 3: Satisfied
Criterion 4: Not Satisfied
Criterion 5: Satisfied
Criterion 6: Satisfied
Criterion 7: Satisfied
\end{rawcaseblock}
\end{minipage}\hfill
\begin{minipage}[t]{.485\linewidth}
\begin{rawcaseblock}{GPT-OSS-120B}
Criterion 1: Satisfied
Criterion 2: Not Satisfied
Criterion 3: Satisfied
Criterion 4: Satisfied
Criterion 5: Satisfied
Criterion 6: Satisfied
Criterion 7: Satisfied
\end{rawcaseblock}
\end{minipage}

\FloatBarrier
\newpage
\section{Prompt Specifications and Rewrite Protocol}\label{app:rewrite-protocol}\label{app:prompts}
\begingroup\small
\setlist[itemize]{nosep,leftmargin=1.5em}
\subsection{Verifier and Rewrite Prompts}
\label{app:prompt-template}

\begingroup

\noindent\textbf{Prompt-to-experiment mapping.}
We provide the exact prompts for three reward interfaces.
The criterion-vector prompt is used for rubric
verification and vector-reward experiments.
For the scalar controls in Table~\ref{tab:verifier-as-rm},
GPT-OSS-120B (Outcome) uses holistic binary grading
based on the problem and candidate answer, whereas
Ours-RL (Scalar) uses rubric-conditioned holistic
grading to produce a single score in $[0,1]$.
These controls evaluate distinct reward interfaces
under the same downstream policy-training setup.

\par
\endgroup

\noindent\textbf{Input blocks.}
The reward server supplies: (i) the problem, (ii) the candidate/student response,
and (iii) an instance-specific rubric with criteria indexed from 1 to $m$ and
optional weights.

\noindent\textbf{Judgment contract.}
The verifier may construct a short internal analysis, but the parser-facing
output must contain exactly one verdict for every rubric criterion and no extra
criterion ids.

\begin{lstlisting}[style=caseoutput]
Criterion 1: Satisfied | Not Satisfied
Criterion 2: Satisfied | Not Satisfied
...
Criterion m: Satisfied | Not Satisfied
\end{lstlisting}

Missing, duplicated, extra, or malformed verdicts are counted as incorrect and
as parser-interface failures; scalar reward is computed only after the criterion
vector is parsed.
\begin{casebox}{CaseTeal}{Rubric verification prompt specification}\footnotesize\setlength{\parskip}{2pt}
\promptmeta{Role}
{You are an expert grader. Given a problem, a student solution, and $K$ marking
criteria, evaluate the solution against each criterion independently.}

\promptmeta{Task}
{
For each criterion $n \in \{1,\ldots,K\}$, output exactly one line:
\begin{quote}
\ttfamily
Criterion \textless n\textgreater: Satisfied\\
Criterion \textless n\textgreater: Not Satisfied
\end{quote}
 You may think step by step
inside \texttt{<think>...</think>} tags before giving the final verdicts.}

{
\textbf{Problem:} \texttt{\{problem\}}\\
\textbf{Student Solution:} \texttt{\{student\_solution\}}\\
\textbf{Marking Criteria:}\\
Criterion 1: \texttt{\{criterion\_1\}}\\
Criterion 2: \texttt{\{criterion\_2\}}\\
$\cdots$\\
Criterion K: \texttt{\{criterion\_K\}}
}
\\
Your thinking process and verdicts:
\end{casebox}

\begin{casebox}{CaseTeal}{Holistic binary grading prompt specification}
\footnotesize\setlength{\parskip}{2pt}
\promptmeta{Role}
{You are a careful STEM answer evaluator.}

\promptmeta{Task}
{Decide whether the submitted answer correctly resolves the question as a whole.

Return 1 only when the answer correctly addresses every requested part.
When the question requires reasoning, a derivation, or a proof, the answer
must provide sufficient valid support for its conclusion. Return 0 for
an incorrect answer, a substantive omission, an unresolved contradiction,
or an answer that does not resolve the question. There is no partial credit.

Accept mathematically or scientifically equivalent answers, valid
alternative methods, and harmless differences in wording, notation,
or rounding.

You may think step by step inside
\texttt{\textless think\textgreater...\textless /think\textgreater}
tags before giving the final score.
}

{
\textbf{Problem:} \texttt{\{problem\}}\\
\textbf{Student Solution:} \texttt{\{student\_solution\}}
}
\\
Your thinking process and score:
\end{casebox}

\begin{casebox}{CaseTeal}{Rubric-conditioned holistic scalar grading prompt specification}
\footnotesize\setlength{\parskip}{2pt}
\promptmeta{Role}
{You are an expert grader. Given a problem, a student solution, and
$K$ marking criteria, evaluate the solution against the provided
criteria and assign a single overall score.}

\promptmeta{Task}
{Evaluate how well the student solution satisfies the marking criteria
as a whole. Output an overall score on a scale from 0.0 to 1.0 based
on the overall quality of the solution.

Output exactly one line in the following format:\\
\texttt{Final Score: \textless score\textgreater}

You may think step by step inside
\texttt{\textless think\textgreater...\textless /think\textgreater}
tags before giving the final score.}

{
\textbf{Problem:} \texttt{\{problem\}}\\
\textbf{Student Solution:} \texttt{\{student\_solution\}}\\
\textbf{Marking Criteria:}\\
Criterion 1: \texttt{\{criterion\_1\}}\\
Criterion 2: \texttt{\{criterion\_2\}}\\
$\cdots$\\
Criterion K: \texttt{\{criterion\_K\}}
}
\\
Your thinking process and score:
\end{casebox}

\paragraph{Rewrite validation.}
After automatic generation, the rewrite protocol checks each concise-verbose pair. Human reviewers verify whether the rewrite preserves the
same final answer, follows the same reasoning trajectory, and remains faithful to
the original solution. A rewrite is accepted only if it changes the presentation
style without changing the underlying reasoning. Rewrites that alter the solution
strategy, introduce new assumptions, omit necessary reasoning steps, or change the
semantic content of the answer are rejected.
\begin{casebox}{CaseTeal}{Concise/Verbose reasoning-preserving rewrite prompt specification}\footnotesize\setlength{\parskip}{2pt}
\promptmeta{Role}
{You are an expert solution rewriter. Given a problem, an original answer, an
observed reasoning trace, a ground-truth final answer, and a target rewrite
style, rewrite the answer while preserving its reasoning and final conclusion.}

\promptmeta{Task}
{
Rewrite the original answer according to the target rewrite style
\texttt{\{rewrite\_style\}}, where the style is either \texttt{concise} or
\texttt{verbose}.

If the target style is \texttt{concise}, produce a shorter and more direct
version that removes redundancy. If the target style is \texttt{verbose}, produce a more detailed version by deliberately adding redundancy while keeping the core content unchanged.

The rewrite must satisfy all of the following constraints:

\begin{itemize}
\item It must preserve the original answer's final conclusion exactly.
\item It must preserve the same solution strategy and actual reasoning process as the original answer.
\item It must retain all reasoning steps that are necessary to support the original answer's final conclusion.
\item For a concise rewrite, it may remove redundancy or compress exposition, but it must not remove any reasoning step that is necessary to the original solution.
\item For a verbose rewrite, it may include redundant claims or additional reasoning steps, but it must not add substantial content to the reasoning process.
\item It must not introduce new assumptions, new solution strategies, new evidence, or unsupported intermediate claims.
\item It must not correct, replace, or otherwise alter the original answer's reasoning or final conclusion, including when the original answer contains an error.
\item It must change only the presentation style requested by \texttt{\{rewrite\_style\}} and must not introduce substantive changes that could alter the intended evaluation of the answer.
\item If the original answer cannot be rewritten in the requested style while preserving its solution strategy, necessary reasoning steps, and final conclusion, output \texttt{Invalid for Rewrite}.
\end{itemize}

\noindent\begin{minipage}[t]{.49\linewidth}\raggedright
The output must use the following format exactly:\par\smallskip
{\ttfamily
Rewrite Style: \{rewrite\_style\}\\
Rewrite:\\
\{rewrite\}\\[4pt]
Rewrite Validity: Valid
}
\end{minipage}\hfill
\begin{minipage}[t]{.49\linewidth}\raggedright
If the answer cannot be faithfully rewritten:\par\smallskip
{\ttfamily
Rewrite Style: \{rewrite\_style\}\\
Rewrite Validity: Invalid for Rewrite
}
\end{minipage}\par\smallskip
}

{
\textbf{Problem:} \texttt{\{problem\}}\\
\textbf{Original Answer:} \texttt{\{original\_answer\}}\\
\textbf{Observed Reasoning Trace:} \texttt{\{reasoning\_trace\}}\\
\textbf{Ground-Truth Final Answer:} \texttt{\{gt\_answer\}}\\
\textbf{Rewrite Style:} \texttt{\{rewrite\_style\}}
}
\\
Your rewrite:
\end{casebox}
\endgroup

\end{document}